\PassOptionsToPackage{table}{xcolor}
\documentclass{article}
\usepackage{iclr2027_conference,times}

\usepackage{amsmath,amsfonts,bm}

\def\eqref#1{equation~\ref{#1}}

\def\1{\bm{1}}

\DeclareMathAlphabet{\mathsfit}{\encodingdefault}{\sfdefault}{m}{sl}
\SetMathAlphabet{\mathsfit}{bold}{\encodingdefault}{\sfdefault}{bx}{n}

\newcommand{\E}{\mathbb{E}}

\newcommand{\R}{\mathbb{R}}

\usepackage[hyphens]{url}
\newcommand{\benchmark}{\textsc{WebsiteBench}}

\usepackage{float}
\usepackage{placeins}
\usepackage{booktabs}
\usepackage{tabularx}
\usepackage{array}
\usepackage{adjustbox}
\usepackage{makecell}
\usepackage{multirow}
\usepackage{pifont}
\usepackage{xcolor}\usepackage{graphicx}
\usepackage{tikz}

\usepackage[breaklinks=true]{hyperref}
\makeatletter
\g@addto@macro{\UrlBigBreaks}{\do\/\do\-\do\_}
\g@addto@macro{\UrlBreaks}{\UrlOrds}
\g@addto@macro{\UrlBreaks}{\do\a\do\b\do\c\do\d\do\e\do\f\do\g\do\h\do\i\do\j\do\k\do\l\do\m\do\n\do\o\do\p\do\q\do\r\do\s\do\t\do\u\do\v\do\w\do\x\do\y\do\z\do\A\do\B\do\C\do\D\do\E\do\F\do\G\do\H\do\I\do\J\do\K\do\L\do\M\do\N\do\O\do\P\do\Q\do\R\do\S\do\T\do\U\do\V\do\W\do\X\do\Y\do\Z\do\0\do\1\do\2\do\3\do\4\do\5\do\6\do\7\do\8\do\9}
\makeatother
\definecolor{RefHeader}{HTML}{EEF0F2}
\definecolor{RefStripe}{HTML}{EFF2FF}
\definecolor{RefRequired}{HTML}{EAF4EE}
\newcommand{\cmark}{\ding{51}}
\newcommand{\xmark}{\ding{55}}
\newcommand{\tablefontsize}{\small}
\newcommand{\reftablesetup}{\tablefontsize\setlength{\tabcolsep}{4pt}\renewcommand{\arraystretch}{1.12}}

\newcommand{\refheader}{\rowcolor{RefHeader}}

\newcommand{\ourmethod}[1]{\textbf{#1}}

\title{\benchmark{}: Can AI Agents Rebuild Websites Through Browser Exploration?}
\usepackage{wb-paper}

\author{\WBline{\WBname{Yuxuan~Zhang}{1,2,*,\S}\hfill\WBname{Yiwen~Xie}{6,*}\hfill\WBname{Haoxiang~Cao}{6,*}\hfill\WBname{Shaoyong~Li}{6,*}\hfill\WBname{Hao~Zhang}{6,*}\hfill\WBname{Dingjie~Song}{9,*}}\WBline{\WBname{Junwen~Miao}{4,*}\hfill\WBname{Tianlin~Qu}{6,*}\hfill\WBname{Xinyang~Bai}{6,*}\hfill\WBname{Yuxuan~Wu}{8,*}\hfill\WBname{Jiarong~Liang}{6,*}\hfill\WBname{Songcheng~Cai}{6,*}}\WBline{\WBname{Qiulin~Shang}{6,*}\hfill\WBname{Qiqi~Lin}{6,*}\hfill\WBname{Rui-Jie~Zhu}{13,*}\hfill\WBname{Cong~Wei}{6,*}\hfill\WBname{Ruoxi~Ning}{6}\hfill\WBname{Ziyang~Wu}{5}}\WBline{\WBname{Yubo~Wang}{14}\hfill\WBname{Cheng~Luo}{7}\hfill\WBname{Haowen~Xue}{6}\hfill\WBname{Yanfu~Chen}{6}\hfill\WBname{Yulin~Qiu}{6}\hfill\WBname{Liya~Zhu}{6}\hfill\WBname{Zonglin~Wu}{6}}\WBline{\WBname{Yipeng~Zhu}{1}\hfill\WBname{Xinrui~Qin}{6}\hfill\WBname{Xiangchao~Chen}{6}\hfill\WBname{Zelin~Zhao}{10}\hfill\WBname{Zining~Huang}{6}\hfill\WBname{Yueyang~Wang}{6}}\WBline{\WBname{Zehao~Jin}{10}\hfill\WBname{Wenlong~Deng}{1}\hfill\WBname{Jingyuan~Zhang}{10}\hfill\WBname{Mingyang~Gao}{6}\hfill\WBname{Jingzhe~Ding}{15}\hfill\WBname{Xingwei~Qu}{11}}\WBline{\WBname{Jiajun~Shi}{6}\hfill\WBname{Keming~Wu}{6}\hfill\WBname{Ziyan~Jiang}{12}\hfill\WBname{Weicheng~Gu}{6}\hfill\WBname{Xian~Wu}{6}\hfill\WBname{Xueguang~Ma}{6}}\WBline{\WBname{Wentao~Ma}{6}\hfill\WBname{Yi~Lu}{6}\hfill\WBname{Yuyu~Zhang}{6}\hfill\WBname{Jimmy~Lin}{6,\textdagger}\hfill\WBname{Haodong~Duan}{6,\textdagger}\hfill\WBname{Rui~Meng}{14,\textdagger}}\WBline{\WBname{Ge~Zhang}{6,\textdagger}\hfill\WBname{Dongfu~Jiang}{6,\textdagger}\hfill\WBname{Wenhu~Chen}{6,\textdagger}\hfill\WBname{Ping~Nie}{6,\S}\hfill\WBname{Shen~Yan}{6,\textdagger}\hfill\WBname{Kelsey~R.~Allen}{1,2,3,\textdagger}}}

\newcommand{\WBaffiliations}{\WBline{\WBaff{1}{University of British Columbia}\hspace{8.5pt}\WBaff{2}{Vector Institute}\hspace{8.5pt}\WBaff{3}{Canada CIFAR AI Chair}\hfil}\WBline{\WBaff{4}{Carnegie Mellon University}\hspace{8.5pt}\WBaff{5}{University of California, Berkeley}\hspace{8.5pt}\WBaff{6}{University of Waterloo}\hfil}\WBline{\WBaff{7}{Caltech}\hspace{8.5pt}\WBaff{8}{University of Oxford}\hspace{8.5pt}\WBaff{9}{Lehigh University}\hfil}\WBline{\WBaff{10}{Georgia Institute of Technology}\hspace{8.5pt}\WBaff{11}{University of Manchester}\hspace{8.5pt}\WBaff{12}{University of California, Santa Barbara}\hfil}\WBline{\WBaff{13}{University of California, Santa Cruz}\hspace{8.5pt}\WBaff{14}{Google}\hspace{8.5pt}\WBaff{15}{Columbia University}\hfil}}

\newcommand{\WBcredits}{\WBmark{*}\kern1.7pt Core Contributors.\qquad
  \WBmark{\S}\kern1.7pt Project Leads.\qquad
  \WBmark{\textdagger}\kern1.7pt Senior Authors.}

\iclrfinalcopy
\begin{document}
\addtocontents{toc}{\protect\setcounter{tocdepth}{-1}}

\maketitle

\begin{abstract}
Can AI agents rebuild a website simply by interacting with it?
We introduce \textbf{\benchmark{}}, a benchmark of 70 full-stack websites built and reviewed by experts.
In each task, an agent has 16 hours to explore a reference website through a browser and build an offline replica that matches its appearance and behavior. The agent can revisit the reference website throughout development but has no access to its source code.
We evaluate reconstructions using 46,916 hidden tests covering page responses, visual fidelity, multi-step interactions, and state persistence across restarts.
Across eight frontier models, overall test pass rates range from 7.3\% to 26.1\%. The best-performing model, Claude Opus 5.5, passes 71.2\% of tests for individual page responses but only 21.8\% of tests for interactive workflows.
Our trajectory analysis reveals three failure modes: (1) underexploration, (2) failure to implement observed behavior, and (3) early stopping despite substantial time remaining. Agents fail to reproduce 89.7\% of the stateful workflows they explore on the reference websites. In a separate experiment on 18 websites, providing Grok 4.6 with human exploration traces increases its mean per-site score from 2.8\% to 9.8\%. These findings suggest that both discovering how a website works and translating that understanding into working code remain significant challenges for current AI agents.
\hyphenpenalty=10000\relax
\WBlinks{https://github.com/TIGER-AI-Lab/WebsiteBench}{https://website-bench.com/}
\end{abstract}

\begin{figure}[t]
  \centering
  \includegraphics[width=\linewidth,keepaspectratio]{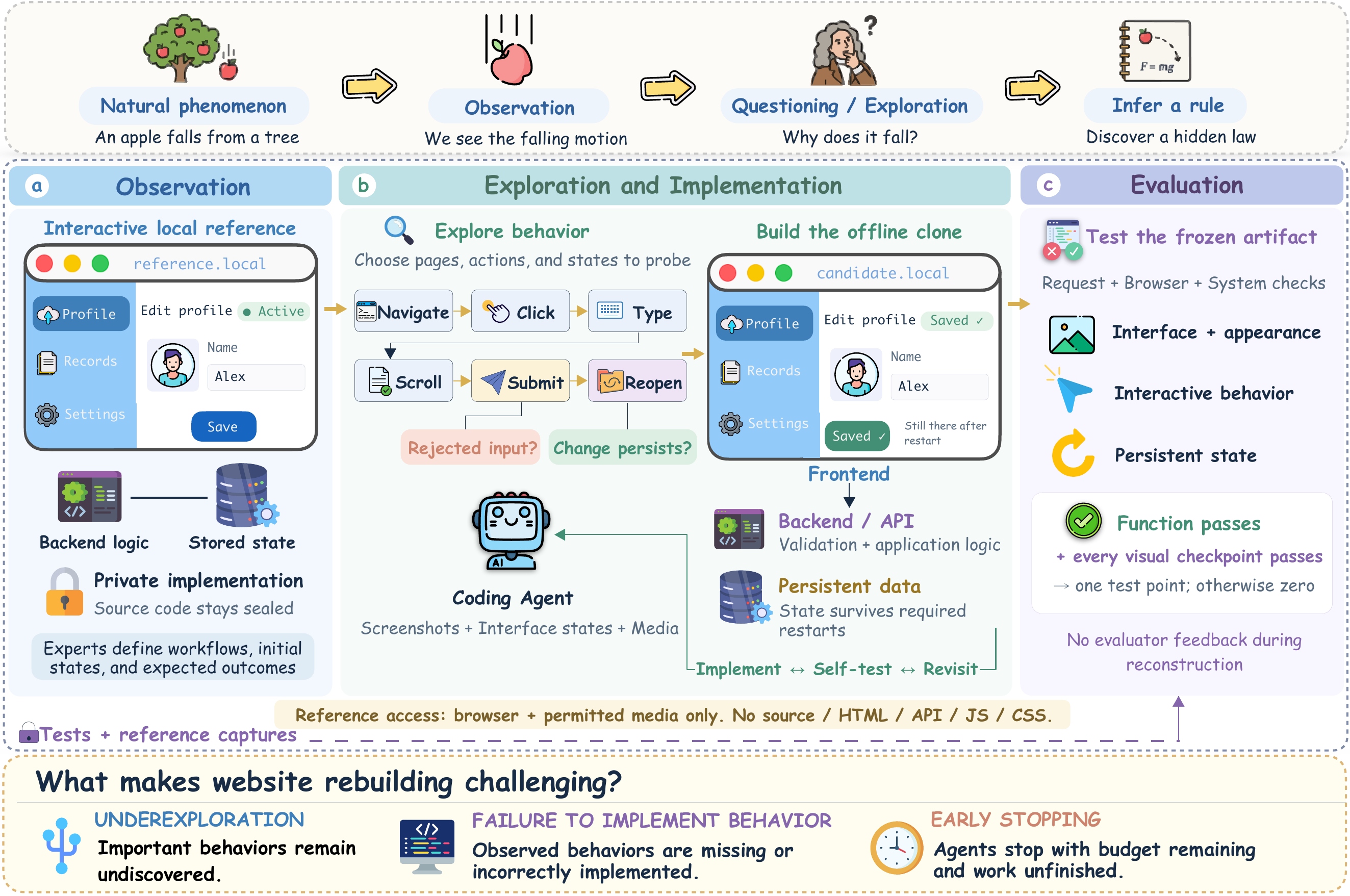}
  \caption{Overview of \benchmark{}, illustrated with a profile-editing example.
  Top: observation prompts active exploration to infer underlying rules.
  (a) Experts build a sealed local reference website whose source code stays hidden.
  (b) Within a 16-hour budget, the agent probes the reference via a browser, builds a runnable offline clone, and revisits the reference during coding and self-testing.
  (c) Without intermediate feedback, hidden tests score the frozen submission on interface appearance, interactive behavior, and persistent state.
  Bottom: three failure modes diagnosed in trajectory analyses (Section~\ref{sec:analysis}).}
  \label{fig:pipeline}
  \vspace{-1em}
\end{figure}
\section{Introduction}
\begin{center}
  \textit{``What I cannot create, I do not understand.''}
  \quad--- Richard Feynman
\end{center}

Just as observing a falling apple prompts active inquiry to infer a hidden law (Figure~\ref{fig:pipeline}, top), Feynman's remark suggests a complementary test of understanding: building a system that reproduces what we observe. Differences between what we build and what we observe can reveal gaps in our understanding and guide further exploration. Can AI agents similarly learn about an unfamiliar environment through interaction and use their observations to recreate it?

Websites provide a concrete testbed for this question: while their visual interfaces are directly observable, uncovering their underlying behavior requires active interaction. For example, a registration form exposes its input fields and buttons, yet only interaction reveals which inputs are valid or whether the created account persists. Many site behaviors depend on hidden state (such as login status), prerequisite actions, or cross-page updates that static screenshots do not reveal. An agent must choose which paths and states to inspect without knowing in advance what it has missed. It must then reproduce the connections it discovers: a form submission may update a record, change another page, and affect what a different user sees. Reconstructing individual pages in isolation fails to capture these dependencies.

Prior benchmarks separate web interaction from website construction. Web-agent benchmarks evaluate whether agents can complete specified tasks on existing sites~\citep{garg2025real,zhou2024webarena}, whereas website-generation benchmarks supply fixed screenshots, sketches, prototypes, or written specifications upfront~\citep{si2025design2code,li2024sketch2code,vision2web}. Neither setting requires an agent to discover a site's behavior through its own interactions and rebuild it as a runnable full-stack application.

To address this gap, we introduce \benchmark{}, a benchmark comprising 70 full-stack website reconstruction tasks across nine website categories. In each task, an agent explores a locally hosted reference website through a browser and rebuilds it as a runnable offline application. These reference websites replicate the core functionality of widely used web services, combining user interfaces, application logic, and persistent data. Specifically, the corpus spans multi-page workflows, state persistence across restarts, and user-dependent behavior.

Figure~\ref{fig:pipeline}(a)--(c) outlines how each task operationalizes this setting across a 16-hour budget. Sixteen web development experts build and cross-review the corpus under shared guidelines: one expert builds each local reference from a specification of pages, forms, controls, workflows, test inputs, and observable outcomes, while a second expert independently reviews it and authors the hidden tests (Figure~\ref{fig:pipeline}(a)). Keeping the reference source sealed forces the agent to uncover stateful behavior through active browser probing and iterative local self-testing without evaluator feedback (Figure~\ref{fig:pipeline}(b)), such as checking whether a newly registered account can still log in during a new session. Evaluation then grades the frozen offline submission on both functional execution and visual checkpoints (Figure~\ref{fig:pipeline}(c)); to keep blind evaluation fair, scored assertions check only behaviors discoverable through the permitted browser interface or public instructions, excluding internal implementation details such as private storage keys or unexposed headers.

We evaluate eight models on \benchmark{}. Test-pooled scores range from 7.3\% to 26.1\%, with Claude~Opus~5.5 scoring highest, showing that current agents struggle to rebuild functional behavior and persistent state from interactive exploration.

Systematic trajectory analyses across all eight models reveal that these low scores are not driven by isolated coding errors, but instead trace consistently to three recurring failure modes spanning exploration, implementation, and run termination (Figure~\ref{fig:pipeline}, bottom; Section~\ref{sec:analysis}, Appendix~\ref{sec:app_cross_model_behavior}):
\begin{itemize}
    \item \textbf{Underexploration of stateful behavior.} Every model covers fewer stateful than read-only browsing workflows over full runs (8.8\%--36.5\% vs.\ 33.8\%--52.9\%) and completes only 6.2\%--32.4\% before the first code edit, with higher-scoring models relying on interleaved post-edit exploration. Across manifest-aligned runs, 61.5\% of failed Browser tests never had their workflow completed during exploration. Strict ordered workflow completion correlates with an $+8.16$ percentage-point higher within-run Browser pass rate (positive in 6/8 models, driven mainly by read-only behaviors as 73/74 strictly completed stateful workflows still fail), unlike merely visiting the target page ($-5.47$ percentage points).

    \item \textbf{Exploration--implementation gap.} Observing a behavior rarely yields a working implementation: 89.7\% of explored stateful workflows still fail in manifest-aligned submissions across all eight models (75.7\%--100.0\%), including 85.3\% for Claude~Opus~5.5, 88.6\% for GPT-6.1~Sol, and 94.6\% for Grok~4.6 despite its highest pre-edit exploration rate.

    \item \textbf{Premature self-termination.} Most models terminate well before the 16-hour budget despite low completion: median durations span 0.99--10.36 hours (68.1\%--100.0\% self-ended), and six of the eight models finish below 5 hours at the median (0.99--4.86 hours, 82.4\%--100.0\% self-ended).
\end{itemize}

In a separate 18-website paired diagnostic subset on Grok~4.6, supplying human exploration traces raises the unweighted site mean from 2.8\% to 9.8\%, primarily by enabling previously failing runs to produce launchable candidates.

Our contributions are:
\begin{itemize}
  \item \textbf{Interactive reconstruction benchmark.} We introduce \benchmark{}, a suite of 70 locally hosted websites requiring agents to infer specifications via active browser exploration and reconstruct full-stack applications evaluated on hidden interactive workflows.
  \item \textbf{Multi-tier hidden evaluation protocol.} We build a hidden test suite of 46,916 checks spanning direct HTTP requests, end-to-end browser workflows with visual checkpoints, and post-restart runtime verification.
  \item \textbf{Empirical evaluation and failure analysis.} Evaluating eight frontier models reveals large performance gaps between page-level request checks and stateful browser workflows; trajectory analyses further isolate shallow stateful exploration, implementation mismatches, and premature self-termination
\end{itemize}
\section{Related Work}
\label{sec:related}

\paragraph{Web and computer-use agent benchmarks.}
WebShop and Mind2Web evaluate shopping tasks and webpage action prediction, respectively \citep{yao2022webshop,deng2023mind2web}. WebArena, VisualWebArena, and WebVoyager assess task completion in self-hosted or live web environments \citep{zhou2024webarena,koh2024visualwebarena,he2024webvoyager}. AgentBench, OSWorld, and GAIA broaden evaluation to diverse environments, desktop use, and general-assistant tasks \citep{liu2023agentbench,xie2024osworld,mialon2023gaia}. More recently, SaaS-Bench targets professional SaaS workflows, while ClawBench evaluates everyday tasks on live websites \citep{shi2026saas,zhang2026clawbench}. In these settings, a ticket-booking task checks whether an agent can complete a purchase. By contrast, the corresponding reconstruction task in \benchmark{} checks whether another user can book a ticket on the agent-built site, look up the order, and still see the seats marked as occupied after a restart.

\paragraph{Code generation and software engineering benchmarks.}
HumanEval, MBPP, and LiveCodeBench evaluate solutions to specified programming problems \citep{chen2021humaneval,austin2021mbpp,jain2024livecodebench}. SWE-bench evaluates issue resolution in existing repositories \citep{jimenez2024swebench}, and ProgramBench evaluates rebuilding programs from scratch using a reference executable and documentation \citep{programbench}. \benchmark{} also evaluates executable software, but agents must infer the target behavior through browser interaction without the reference source code.

\paragraph{Website generation and reconstruction benchmarks.}
Design2Code studies screenshot-to-code generation, while Interaction2Code evaluates interactive webpage generation from interactive prototypes \citep{si2025design2code,Xiao_2025}. VISTA varies textual, visual, and structural inputs alongside development-stack constraints \citep{guo2026vistaendtoendbenchmarkvisual}. Vision2Web provides prototypes, assets, and written requirements \citep{vision2web}. UI2App supplies static screenshots, and IWR-Bench supplies an interaction video \citep{chen2026ui2appbenchmarkingvisualinteraction,chen2026iwrbench}. All of these benchmarks give the model fixed inputs upfront. In \benchmark{}, the agent receives task instructions and browser access to a running reference website. No inventory lists the pages, workflows, or stored records that the agent must rebuild. The agent chooses which interactions to perform and may revisit the reference during implementation. Appendix~\ref{sec:app_related_work} (Table~\ref{tab:benchmark_comparison}) details this comparison across input source, scale, specification format, agent objective, output artifact, and evaluation criteria.
\section{\benchmark{}}
\label{sec:benchmark}

\subsection{Task Definition}
\label{sec:task}

\begin{figure}[t]
\centering\includegraphics[width=\linewidth]{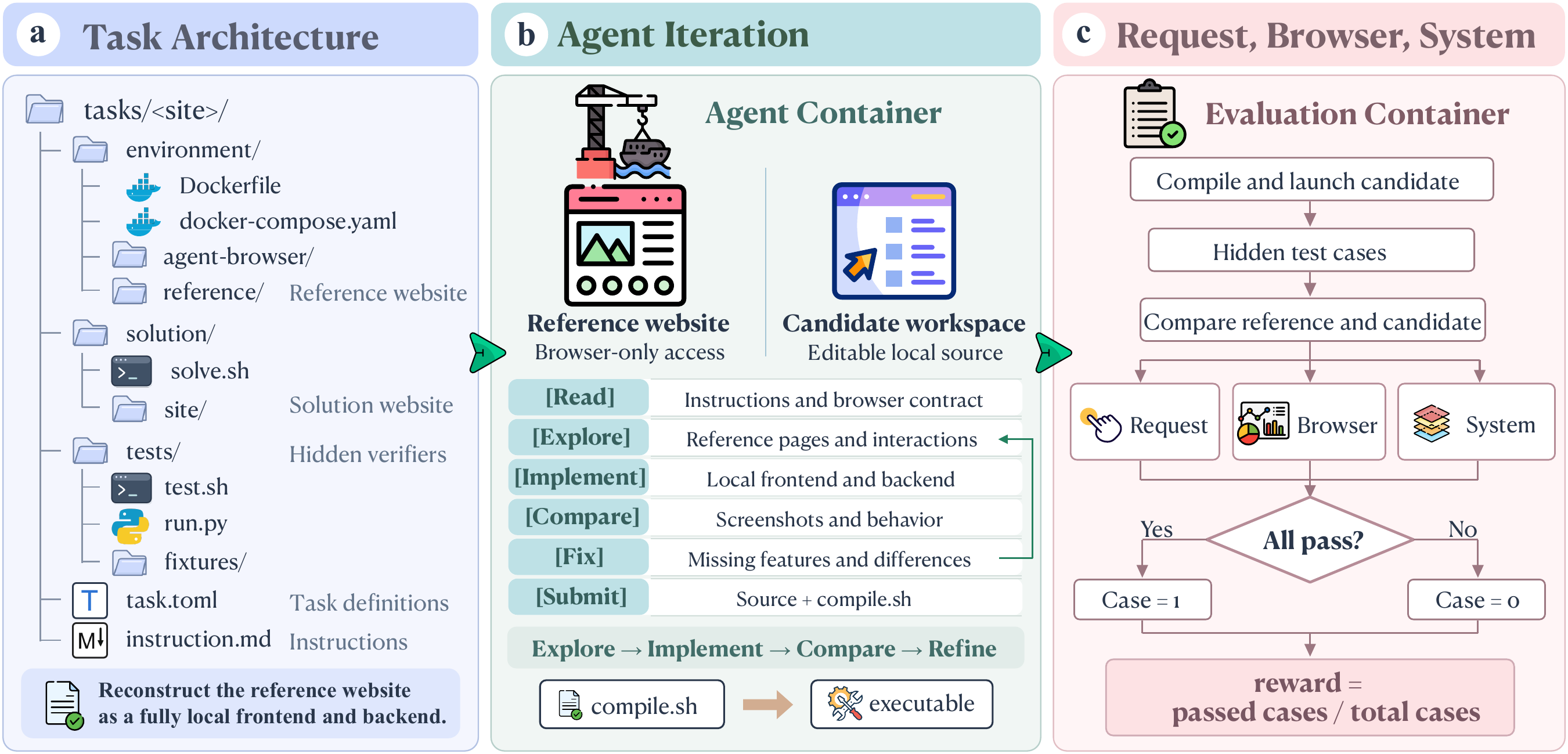}
\caption{\benchmark{} task architecture and execution pipeline.
(a) Task bundle separating agent-visible instructions and container setup from the sealed reference website, oracle solution, and hidden verifiers.
(b) Agent container enforcing browser-only reference access during iterative local implementation and offline packaging via \texttt{compile.sh}.
(c) Isolated evaluation container compiling the submission from source and scoring hidden tests across Request, Browser, and System tiers (Section~\ref{sec:scoring}).}
\label{fig:task_structure_pipeline}
\end{figure}

Each \benchmark{} task separates benchmark packaging, agent execution, and offline grading across three isolated stages (Figure~\ref{fig:task_structure_pipeline}).
At the task-bundle level (Figure~\ref{fig:task_structure_pipeline}(a)), each site packages a fixed local replica of a widely used web service alongside its container environment, an expert-verified oracle solution used for test validation, hidden verifiers, and public instructions.
Hosting a frozen local reference prevents live-site drift and keeps evaluation reproducible across models, while partitioning the bundle ensures that the reference source, oracle solution, and hidden tests stay outside the agent's reach.

During generation inside the agent container (Figure~\ref{fig:task_structure_pipeline}(b)), the agent interacts with the reference only through a restricted browser gateway while building its candidate in a separate local workspace.
Through this gateway, the agent can navigate, interact with controls, retrieve permitted media (images and fonts), and inspect viewport screenshots, page metadata, and indexed interactive elements; JavaScript, CSS, HTML exports, API responses, and server-side source code remain blocked.
Because the local workspace supports full development and browser checks, the agent can iteratively compare its candidate against reference observations and revisit the reference at any point, while hidden tests and evaluator feedback remain withheld.
At submission, packaging source code with \texttt{compile.sh} enables offline compilation into a self-contained \texttt{executable} that satisfies a public runtime specification (Appendix~\ref{sec:app_protocol}), decoupling observable behavior from the reference's programming language or internal code layout.
Once generation ends, a separate evaluation container (Figure~\ref{fig:task_structure_pipeline}(c)) removes prebuilt artifacts, compiles the submission without public network access, and executes the hidden tests described in Sections~\ref{sec:test_authoring}--\ref{sec:scoring}.

\subsection{Corpus Composition and Expert Verification}
\label{sec:expert_construction}

In \benchmark{}, each reference website is a self-contained local replica modeled after the core functionality of an existing public web service across nine categories (Table~\ref{tab:category_inventory}), ranging from e-commerce and retail to jobs and careers. External dependencies are replaced with deterministic local substitutes, including a local email inbox for verification codes and a local payment sandbox that processes no live charges. Corpus and test-suite scale statistics across all 70 tasks and the 20-site analysis subset (Section~\ref{sec:analysis}) are reported in Table~\ref{tab:corpus_scale} (Appendix~\ref{sec:app_corpus_scale}).

\begin{table}[t]
\centering
\tablefontsize\setlength{\tabcolsep}{6pt}\renewcommand{\arraystretch}{1.15}
\definecolor{WBTableStripe}{HTML}{FAFBFF}
\caption{\benchmark{} task categories across the 70-website corpus, with example modeled public services (both sites are listed for Jobs \& careers).}
\label{tab:category_inventory}
\vspace{3pt}
\begin{tabularx}{\textwidth}{@{}>{\raggedright\arraybackslash}p{0.28\textwidth}>{\centering\arraybackslash}p{0.09\textwidth}>{\centering\arraybackslash}p{0.11\textwidth}>{\raggedright\arraybackslash}X@{}}
\toprule
\textbf{Category} & \textbf{Sites} & \textbf{Share} & \textbf{Example Websites} \\
\midrule
E-commerce \& retail & 20 & 28.6\% & Amazon, Target, Lowe's \\
\rowcolor{WBTableStripe}Food \& dining & 11 & 15.7\% & EveryPlate, OpenTable, Uber Eats \\
Professional services & 9 & 12.9\% & TaskRabbit, Angi, LegalNature \\
\rowcolor{WBTableStripe}Content \& community & 8 & 11.4\% & Medium, Meetup, IMDb \\
Events \& entertainment & 6 & 8.6\% & Fandango, AMC Theatres, Eventbrite \\
\rowcolor{WBTableStripe}Productivity \& SaaS & 5 & 7.1\% & Airtable, Asana, Notion \\
Travel \& outdoors & 5 & 7.1\% & Hipcamp, Tripadvisor, TripIt \\
\rowcolor{WBTableStripe}Education & 4 & 5.7\% & LeetCode, Blinkist, RateMyProfessors \\
Jobs \& careers & 2 & 2.9\% & LinkedIn, Simplify-Jobs \\
\midrule
\textbf{Total} & \textbf{70} & \textbf{100.0\%} & \\
\bottomrule
\end{tabularx}
\end{table}

As a concrete task example, Fandango requires an agent to discover movie listings, showtimes, seat selection, checkout confirmation, and ticket history through browser exploration alone. In a typical multi-step booking flow, a user selects seats (e.g., E2–E4) within ticket limits and reviews the calculated total (\$67.87 including fees and tax); upon confirmation, the application must clear the active selection and persist the booked seats as shared inventory across accounts and restarts.

Across all 70 tasks, 16 web development experts design, build, and verify such reference websites and their hidden test suites. For each task, one expert builds the local reference implementation under a standardized layout, while a second expert independently reviews it for functional bugs and workflow coverage before authoring the hidden tests.

\subsection{Test Coverage}
\label{sec:test_authoring}

To evaluate reconstruction correctness, the reviewing expert builds a hidden test suite. Although they may inspect the reference implementation to ensure coverage of pages, workflows, and observable outcomes, scoring is restricted to discoverable behaviors rather than internal details. Each scored assertion is audited to confirm that its target behavior is discoverable via the permitted browser interface or public instructions and exercised by test actions, and that the check separates correct implementations from plausible errors (Appendix~\ref{sec:app_inventory}). Returning to the Fandango example, a test may verify that the booked seats (E2–E4) remain occupied across restarts because that state is observable in the browser; however, it cannot require matching database field names, private storage keys, internal fields, or unexposed response headers.

Across the 70 tasks, the 46,916 hidden tests span the three tiers in Figure~\ref{fig:task_structure_pipeline} (c):
(1) \textbf{Request} (T1, 2,841 tests) evaluates localized, unit-level behaviors via direct HTTP requests targeting user-observable page routes and rendered form submissions;
(2) \textbf{Browser} (T2, 39,765 tests) executes end-to-end interactive workflows through two fixed executors, Playwright and Browser Use; and
(3) \textbf{System} (T3, 4,310 tests) verifies system-level runtime and operational requirements, including offline compilation, restart handling, process health, and security checks.

Within Browser (T2), tests are further subdivided by behavioral scope into immediate interface responses (18,454 tests); observable state changes (11,152 tests); and persistence, user isolation, or recovery after rejected actions (10,159 tests). In the Fandango booking flow above, these three categories respectively check input validation feedback during seat selection (such as enforcing ticket limits), updated order records in ticket history after checkout confirmation, and retention of booked seats across accounts and restarts.

Of the 39,765 Browser tests, 9,792 (24.6\%) also include visual checkpoints that compare designated unmasked screenshot regions against the reference using baseline-normalized SSIM (Appendix~\ref{sec:app_evaluator}). If any visual checkpoint falls below the threshold $\tau = 0.99$, the test receives zero credit even when its functional checks pass.

Across all 70 tasks, all hidden tests passed in two independent validation runs on the reference implementations, verifying test determinism (Appendix~\ref{sec:app_validation}).

\subsection{Evaluation and Scoring}
\label{sec:scoring}

After reconstruction ends, the evaluation container (Figure~\ref{fig:task_structure_pipeline}(c)) builds the submission offline and grades the resulting website against the hidden test suite. A test receives full credit ($p_i = 1$) only when its functional checks succeed and all specified visual checkpoints meet the similarity threshold $\tau = 0.99$. For Browser (T2) workflow tests, Playwright and Browser Use each run the workflow independently with a separate candidate runtime and browser state. Functional credit ($F_i = 1$) requires both deterministic executors to pass so that credit does not depend on a single browser driver or run, and visual checkpoints are evaluated in separate Playwright replays. Formally, let $F_i \in \{0, 1\}$ denote functional success for test $i$, $\mathcal{V}_i$ the set of declared visual checkpoints, and $v_{ik} \in [0, 1]$ the normalized visual similarity of the target region at checkpoint $k$:
\begin{equation}
\label{eq:test_score}
p_i = F_i \prod_{k \in \mathcal{V}_i} \mathbf{1}[v_{ik} \ge \tau], \qquad S_{c,s,r} = \frac{100}{N_s} \sum_{i=1}^{N_s} p_i.
\end{equation}
Here, $N_s$ is the total number of tests for website $s$, and $c$ and $r$ denote the agent configuration and trial index, respectively. For tests without visual checkpoints ($\mathcal{V}_i = \emptyset$), the product equals 1, so credit depends solely on functional success. All tests have equal weight without partial credit.

Submissions disqualified for unauthorized reference copying by an independent offline code-similarity and copying audit receive zero credit; none of the eligible main-evaluation trials were disqualified.
\section{Experimental Setup}
\label{sec:experimental_setup}

\subsection{Models and Experimental Settings}
\label{sec:models_settings}
\paragraph{Models.}
We evaluate eight models on \benchmark{}: four proprietary models (Claude Opus~5.5~\citep{anthropic2026opus55}, GPT-6.1~Sol~\citep{gpt61sol}, Claude~Opus~5~\citep{claudeopus5}, and Grok~4.6~\citep{grok}) and four open-source models (GLM-5.3-Flash~\citep{glm}, DeepSeek-V4.1-Flash~\citep{deepseek}, Kimi~K3~\citep{kimi}, and Qwen3.8-Max~\citep{qwen38}).

We run all models under the Harbor (v0.25.0) evaluation framework with identical task instructions, reference browser gateway, and 16-hour budget: seven models run through Claude Code (v2.1.268), while GPT-6.1~Sol runs through Codex CLI (v0.160.0--v0.162.1). Table~\ref{tab:model_configuration} in Appendix~\ref{sec:app_experimental_details} lists the agent settings.

\paragraph{Budgets and execution.}
We schedule one trial per model and website under a 16-hour generation limit covering all exploration, implementation, and local testing. The initial instructions
specify where to store the reconstructed artifacts and the required
entry point.

\subsection{Evaluation Metrics}
\label{sec:metrics}

\paragraph{Overall reconstruction score.}
Our primary metric pools tests across each model's eligible websites.
Each eligible trial contributes its site's declared number of tests:
\begin{equation}
M_c
=
\frac{\sum_{s\in\mathcal S}N_s
\sum_{r\in\mathcal R_{c,s}}P_{c,s,r}}
{\sum_{s\in\mathcal S}N_s|\mathcal R_{c,s}|}.
\label{eq:test_pooled}
\end{equation}
Here $P_{c,s,r} = q_{c,s,r} S_{c,s,r}$ is the trial score of model $c$ on site $s$ in trial $r$ after copying disqualification, where $q_{c,s,r} = 0$ if disqualified and $q_{c,s,r} = 1$ otherwise. The set $\mathcal{R}_{c,s}$ contains the eligible trials for model $c$ on site $s$, $N_s$ is the test count for site $s$ (302 on Hipcamp to 2{,}016 on EveryPlate), and $\mathcal{S}$ is the shared 70-site set ($\sum_{s\in\mathcal{S}} N_s = 46{,}916$). Because $M_c$ pools tests with equal weight, sites with more tests carry greater influence. Under our trial-accounting rules (Appendix~\ref{sec:app_experimental_details}), copying-disqualified trials ($q_{c,s,r} = 0$), missing submissions, and candidate build or runtime failures remain in $\mathcal{R}_{c,s}$ with $P_{c,s,r} = 0$: they contribute zero to the numerator while keeping all $N_s$ tests for site $s$ in the denominator.

By contrast, trials invalidated by infrastructure failures are excluded from $\mathcal{R}_{c,s}$ and omitted from both the numerator and the denominator. In the main evaluation, each site has at most one eligible trial ($|\mathcal{R}_{c,s}| \in \{0,1\}$); each model has 67--70 eligible sites, with 0--3 infrastructure-invalidated sites excluded from both Equation~\ref{eq:test_pooled} and paired comparisons (per-model eligible site counts are listed in Appendix Table~\ref{tab:cross_model_stopping}). We report $M_c$ as \textit{Overall} and use unweighted site means for subset analyses (Section~\ref{sec:analysis_human_exploration}, Appendix~\ref{sec:analysis_website_difficulty}).

\paragraph{Performance breakdowns.}
We report test-pooled pass rates separately for Request, Browser, and System tests by applying Equation~\ref{eq:test_pooled} to each test tier, with binary test outcomes defined in Equation~\ref{eq:test_score} and copying disqualification applied.

\paragraph{Resource use.}
We report mean cost, token usage, and agent turns (where each turn may invoke one or more tool calls) for trials with available usage records.
\section{Results}
\label{sec:results}
\begin{table}[t]
\centering\tablefontsize\setlength{\tabcolsep}{4pt}\renewcommand{\arraystretch}{1.28}
\definecolor{WBTableStripe}{HTML}{FAFBFF}
\caption{Reconstruction performance and resource usage. Overall is the test-pooled score $M_c$ across each model's eligible websites in the 70-website corpus (67--70 sites per model; Appendix Table~\ref{tab:cross_model_stopping}). Overall and tier-specific scores (Request, Browser, and System) are percentages; the highest score in each performance column is in bold. Cost, tokens, and turns are averages per task, and token counts include input and output tokens.}
\label{tab:main_results}
\vspace{3pt}
\begin{tabularx}{\textwidth}{@{}>{\raggedright\arraybackslash}p{0.26\textwidth}>{\centering\arraybackslash}X*{3}{>{\centering\arraybackslash}X}>{\centering\arraybackslash}X>{\centering\arraybackslash}p{0.11\textwidth}>{\centering\arraybackslash}X@{}}
\toprule
\multirow{2}{*}[-2.5pt]{\textbf{Model}} & \multirow{2}{*}[-2.5pt]{\makecell[c]{\textbf{Overall}\\\textbf{(\%)}}} &
\multicolumn{3}{c}{\textbf{Test Tier (\%)}} &
\multicolumn{3}{c}{\textbf{Mean Resource Use}} \\
\cmidrule(lr){3-5}\cmidrule(lr){6-8}
 & &
\textbf{Request} &
\textbf{Browser} &
\textbf{System} &
\textbf{Cost} &
\textbf{Tokens} &
\textbf{Turns} \\
\midrule
\makebox[1.25em][c]{\raisebox{-0.18\height}{\includegraphics[width=1.1em,height=1.05em,keepaspectratio]{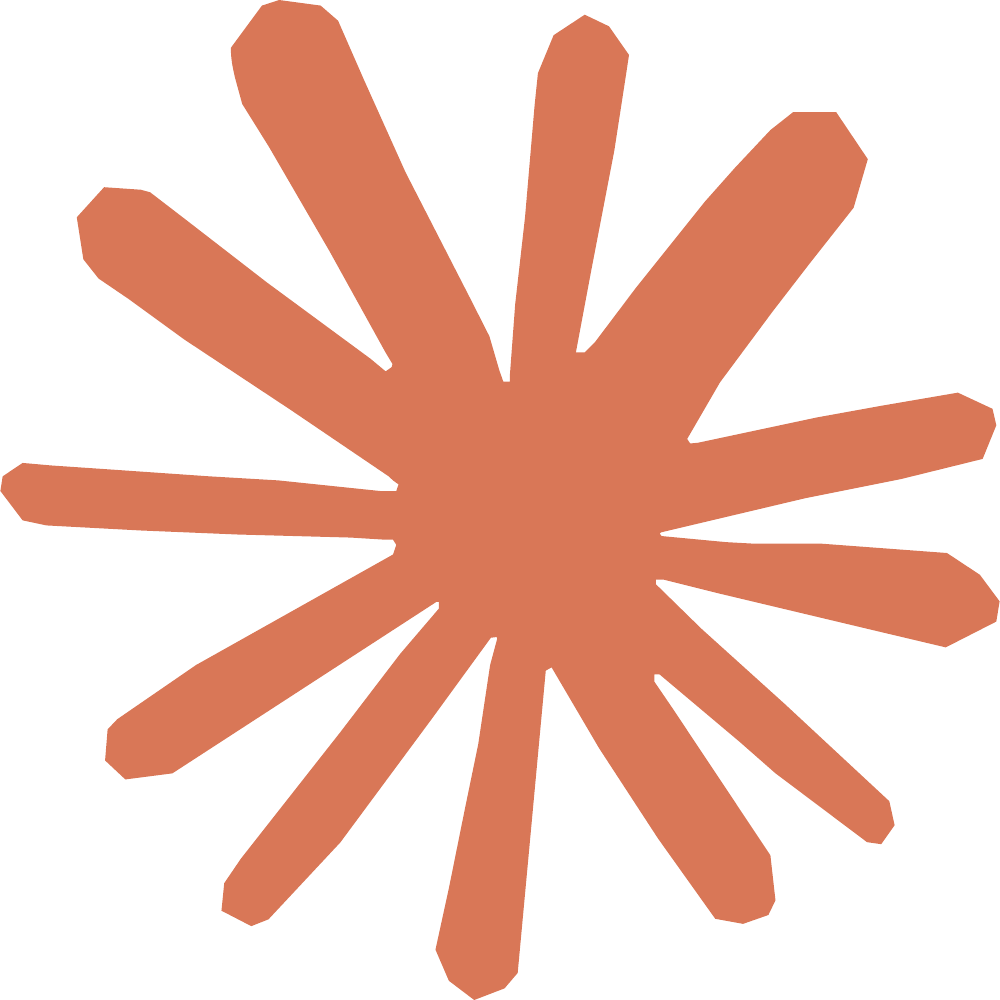}}}\hspace{0.28em}Claude Opus 5.5 & \textbf{26.1} & \textbf{71.2} & \textbf{21.8} & \textbf{35.7} & \$305.1 & 1,095.6M & 2,234.8 \\
\rowcolor{WBTableStripe}\makebox[1.25em][c]{\raisebox{-0.18\height}{\includegraphics[width=1.1em,height=1.05em,keepaspectratio]{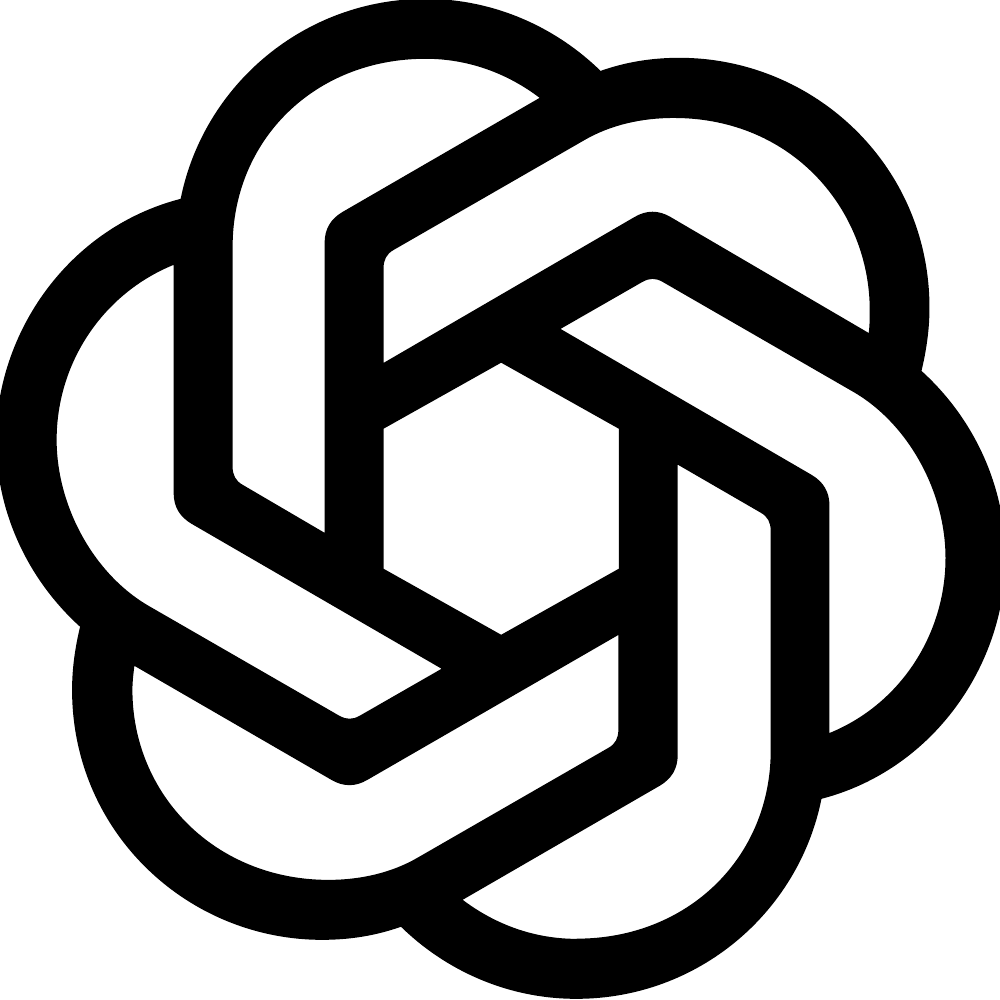}}}\hspace{0.28em}GPT-6.1 Sol & 20.2 & 59.7 & 15.9 & 31.8 & \$35.8 & 136.5M & 1,023.1 \\
\makebox[1.25em][c]{\raisebox{-0.18\height}{\includegraphics[width=1.1em,height=1.05em,keepaspectratio]{logoclaude.pdf}}}\hspace{0.28em}Claude Opus 5 & 17.1 & 58.8 & 12.9 & 28.8 & \$202.0 & 352.6M & 807.8 \\
\rowcolor{WBTableStripe}\makebox[1.25em][c]{\raisebox{-0.18\height}{\includegraphics[width=1.1em,height=1.05em,keepaspectratio]{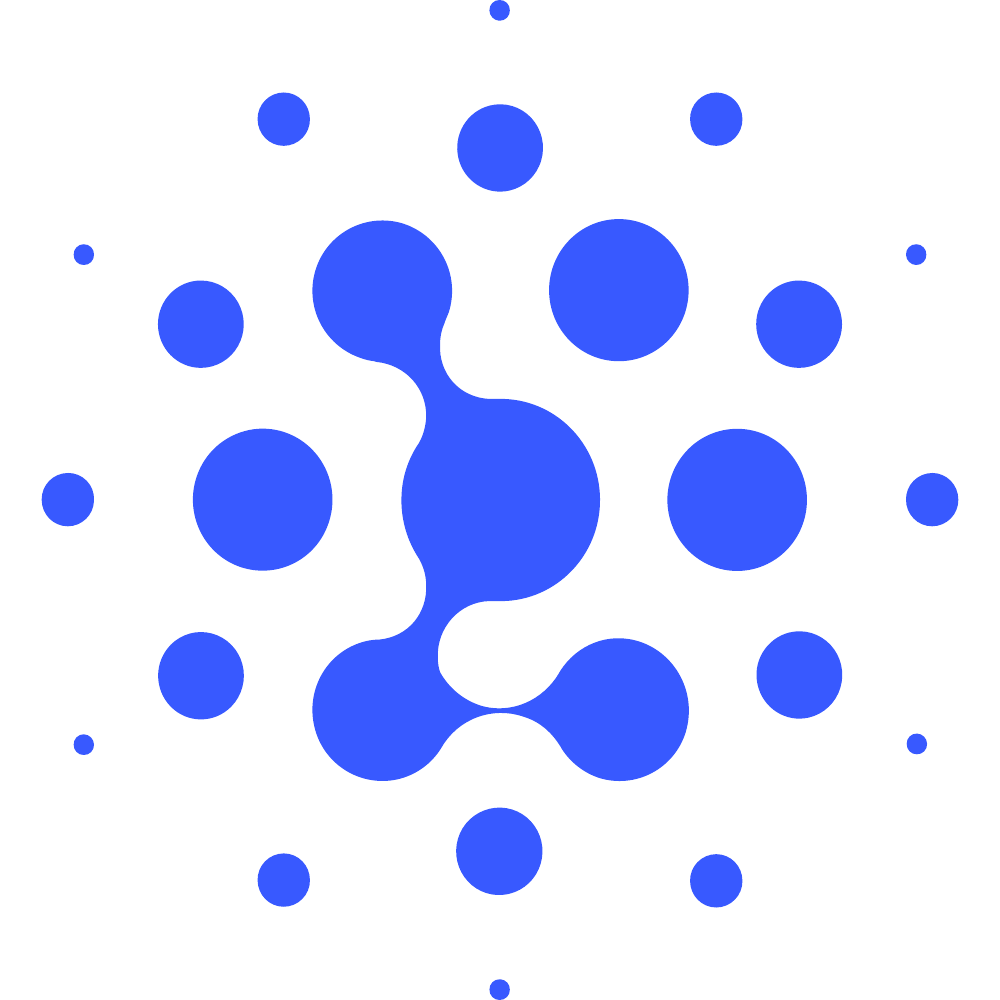}}}\hspace{0.28em}GLM-5.3-Flash & 14.7 & 42.6 & 11.4 & 26.2 & \$4.9 & 154.2M & 565.2 \\
\makebox[1.25em][c]{\raisebox{-0.18\height}{\includegraphics[width=1.1em,height=1.05em,keepaspectratio]{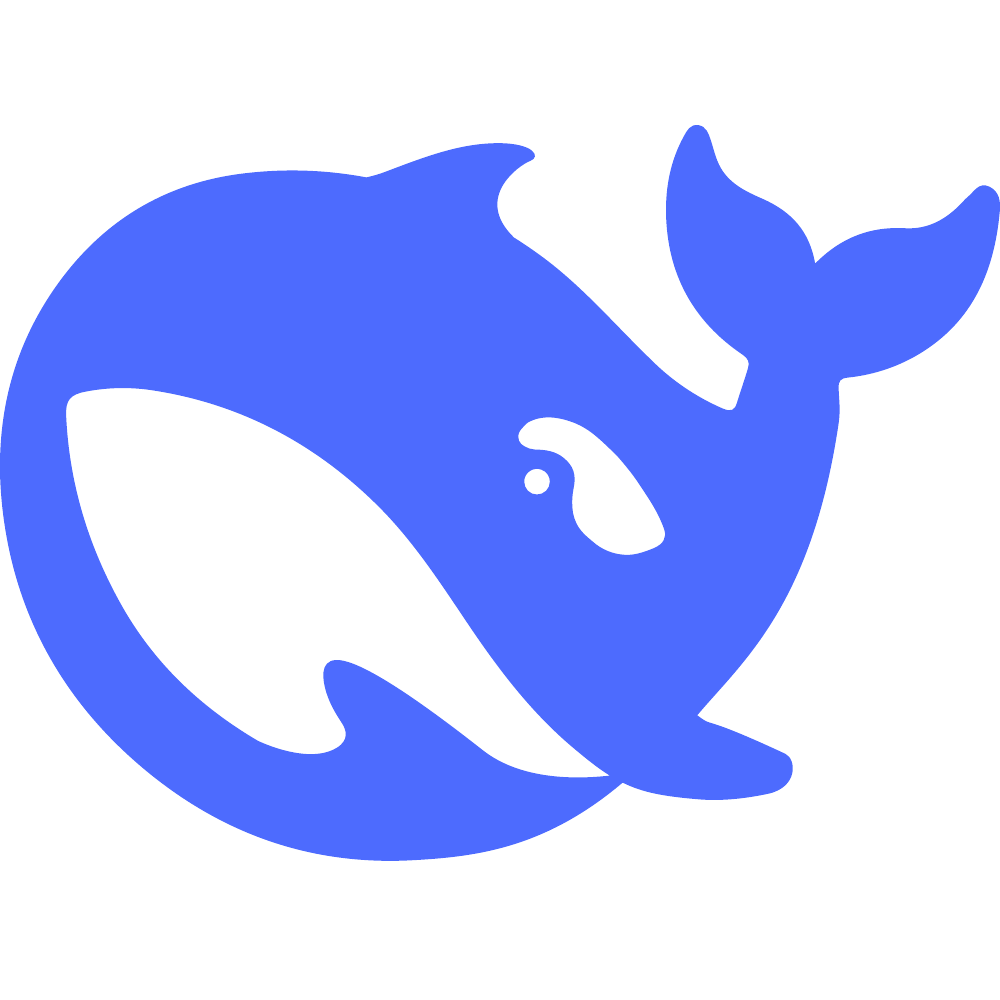}}}\hspace{0.28em}DeepSeek-V4.1-Flash & 13.5 & 39.9 & 9.8 & 29.7 & \$4.6 & 133.1M & 583.3 \\
\rowcolor{WBTableStripe}\makebox[1.25em][c]{\raisebox{-0.18\height}{\includegraphics[width=1.1em,height=1.05em,keepaspectratio]{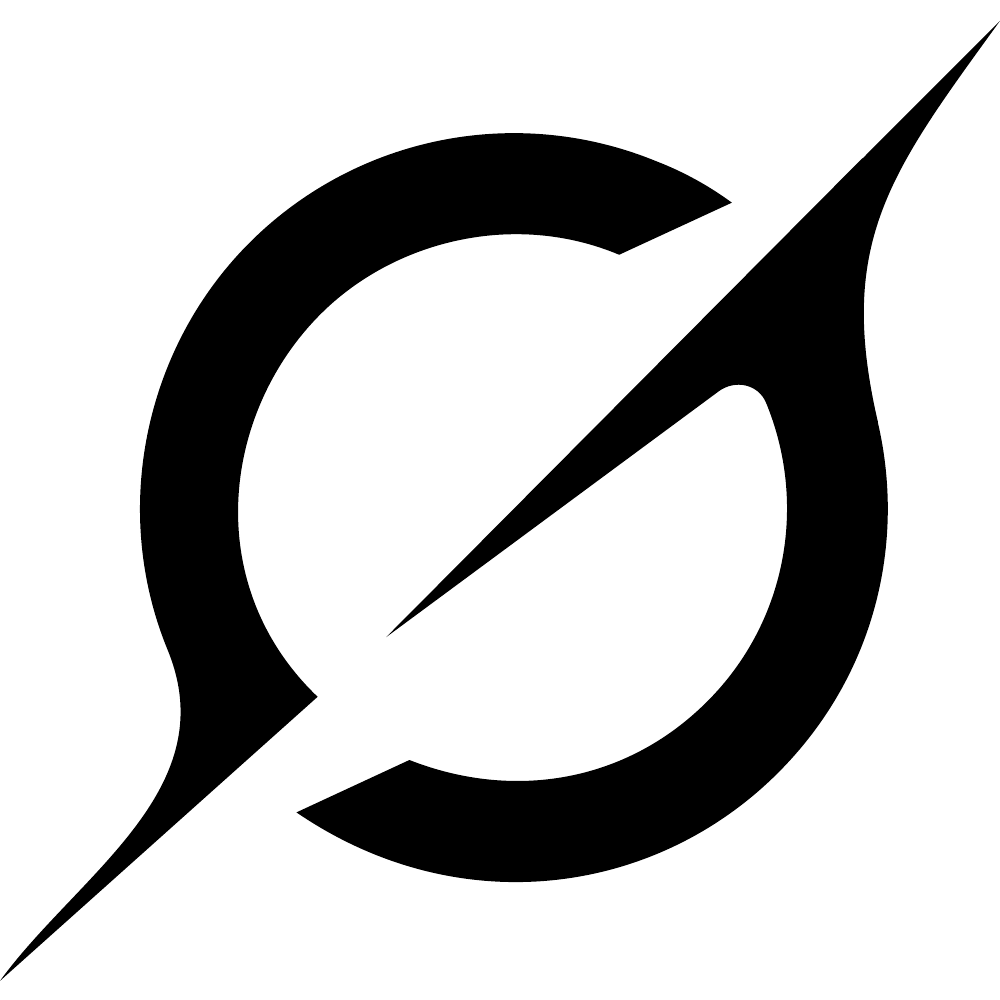}}}\hspace{0.28em}Grok 4.6 & 12.1 & 39.3 & 8.3 & 29.5 & \$75.0 & 37.1M & 396.5 \\
\makebox[1.25em][c]{\raisebox{-0.18\height}{\includegraphics[width=1.1em,height=1.05em,keepaspectratio]{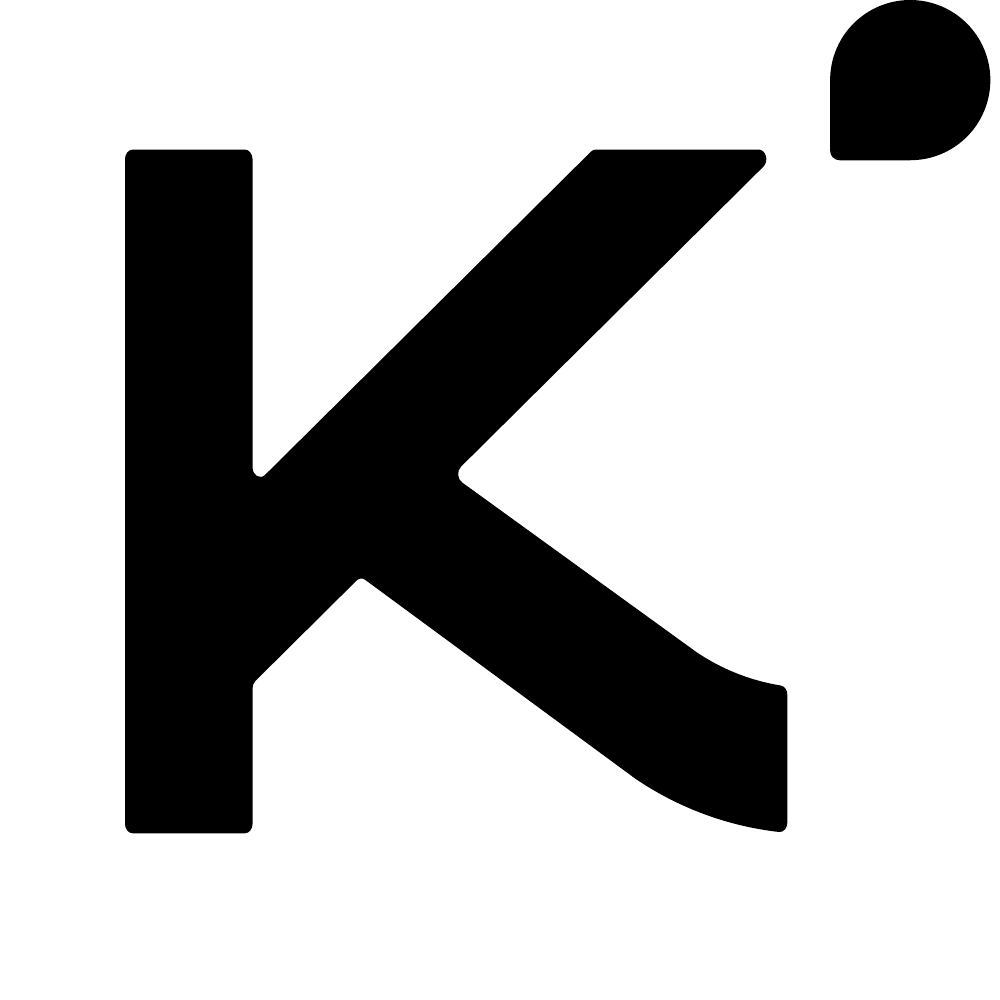}}}\hspace{0.28em}Kimi K3 & 10.6 & 41.0 & 6.8 & 25.6 & \$36.1 & 83.7M & 574.1 \\
\rowcolor{WBTableStripe}\makebox[1.25em][c]{\raisebox{-0.18\height}{\includegraphics[width=1.1em,height=1.05em,keepaspectratio]{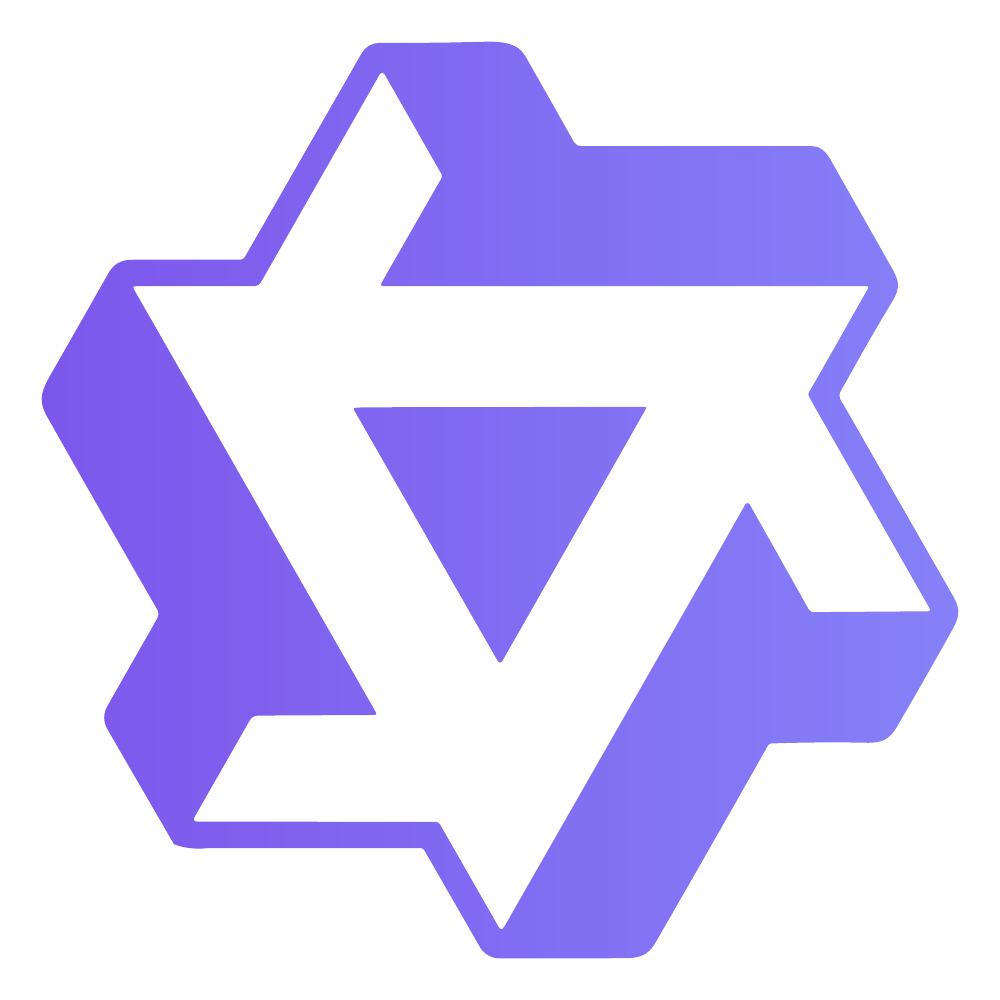}}}\hspace{0.28em}Qwen3.8-Max & 7.3 & 28.7 & 4.1 & 22.8 & \$9.6 & 30.3M & 253.5 \\
\bottomrule\end{tabularx}
\end{table}

\subsection{Overall Reconstruction Performance}

\begin{figure}[t]
  \centering
  \includegraphics[width=\linewidth]{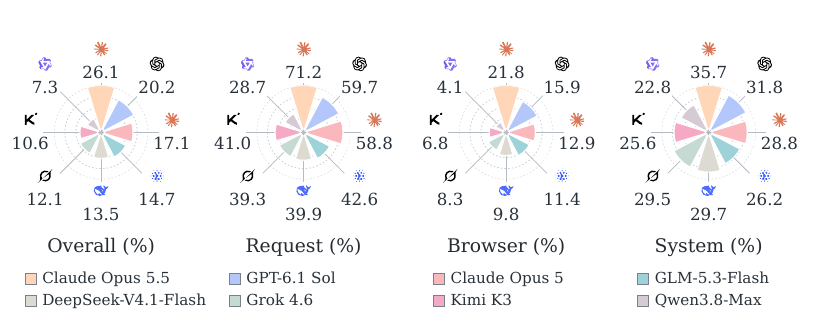}
  \caption{Performance of evaluated models on \benchmark{}.
  Clockwise from the top: Claude~Opus~5.5, GPT-6.1~Sol, Claude~Opus~5,
  GLM-5.3-Flash, DeepSeek-V4.1-Flash, Grok~4.6, Kimi~K3, and Qwen3.8-Max.
  Scores (\%) match Table~\ref{tab:main_results}. Bars start at zero at the inner circle.
  The Overall, Request, Browser, and System panels are scaled independently to
  their highest scores of 26.1\%, 71.2\%, 21.8\%, and 35.7\%, respectively.}
  \label{fig:overall_model_ranking}
\end{figure}

\paragraph{Models recover isolated routes far better than underlying website logic.}
Full-stack black-box reconstruction remains largely unsolved: overall test-pooled pass rates span 7.3\% (Qwen3.8-Max) to 26.1\% (Claude~Opus~5.5), leaving nearly three-quarters of hidden tests unsolved even for the top model (Table~\ref{tab:main_results}, Figure~\ref{fig:overall_model_ranking}).
These low aggregate scores reflect a structural bottleneck on underlying stateful logic rather than uniform failure across test tiers.
From Qwen3.8-Max to Claude~Opus~5.5, Request (T1) pass rates rise by 42.5 percentage points (28.7\% to 71.2\%), whereas Browser (T2) pass rates rise by only 17.7 percentage points (4.1\% to 21.8\%).
Stronger models therefore widen rather than close the T1-to-T2 gap, from 24.6 to 49.4 percentage points across the eight models, and even Claude~Opus~5.5 achieves a Browser pass rate less than one-third of its Request pass rate (21.8\% vs.\ 71.2\%).

Because Browser tests evaluate multi-step workflows, cross-page state transitions, and post-restart persistence and constitute 84.8\% of the hidden suite (39,765 of 46,916 tests), Overall rank matches Browser rank identically across all eight models.
System (T3) pass rates span 12.9 percentage points (22.8\% to 35.7\%), and the ranking differs from the Overall ranking.
Claude~Opus~5.5 leads on System (35.7\%), ahead of GPT-6.1~Sol (31.8\%). DeepSeek-V4.1-Flash and Grok~4.6 both outperform Claude~Opus~5 and GLM-5.3-Flash on this tier.
Recovering isolated page responses (T1) and packaging a buildable, restart-compliant service (T3) thus separate cleanly from reconstructing the hidden stateful behavior behind the interface (T2).

\paragraph{Rankings hold across websites and cut across release types.}
Proprietary models average 18.9\% Overall compared with 11.5\% for open-source models, yet closed weights alone do not determine tier: the top two open-source models (GLM-5.3-Flash at 14.7\% and DeepSeek-V4.1-Flash at 13.5\%) outperform Grok~4.6 (12.1\%).

Because $M_c$ in Equation~\ref{eq:test_pooled} weights each site by its test count (302 to 2,016 tests), we verify that aggregate rankings are not driven by a few test-heavy sites using equal-weight site-level paired comparisons over sites eligible for both models, with 10,000 site-cluster bootstrap resamples over archived per-site score records (Appendix~\ref{sec:app_experimental_details}).
Claude~Opus~5.5 outperforms every other evaluated model on 77.9\%--95.7\% of shared sites, with mean per-site gains of +4.69 to +17.50 percentage points and all 95\% confidence intervals strictly above zero (including +4.69 points over GPT-6.1~Sol, 95\% CI [+2.18, +7.14], winning 53 of 68 shared sites (77.9\%)).
GPT-6.1~Sol likewise outperforms every lower-ranked model on 61.2\%--91.2\% of shared sites (+2.96 to +12.82 points, all 95\% CIs strictly above zero, including +2.96 points over Claude~Opus~5, 95\% CI [+0.56, +5.59]).

\subsection{Resource Use}

\begin{figure}[t]
  \centering
  \includegraphics[width=\linewidth]{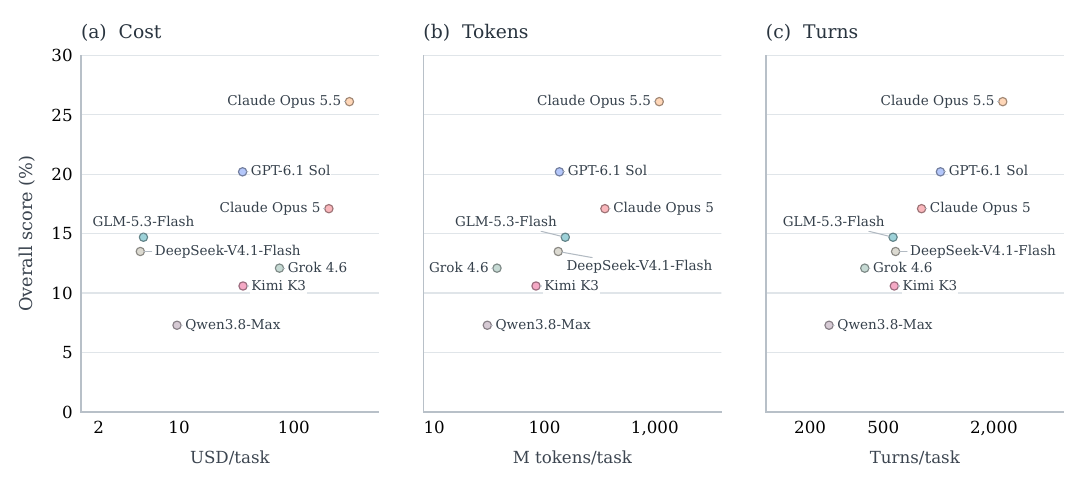}
  \caption{Resource use and reconstruction performance on \benchmark{}.
Each point represents a model from Table~\ref{tab:main_results}.
Cost, token usage, and turns are means per reconstruction attempt.
Horizontal axes use logarithmic scales.}
  \label{fig:resource_score}
\end{figure}

\paragraph{Scaling test-time compute yields steep diminishing returns on hidden logic.}
Longer trajectories and higher token budgets broadly accompany higher scores (Figure~\ref{fig:resource_score}(b)--(c)), yet raw compute volume encounters sharp diminishing returns on stateful reconstruction.
Moving from GPT-6.1~Sol to Claude~Opus~5.5 uses 8.0$\times$ as many tokens (136.5M to 1,095.6M) and 2.2$\times$ as many turns (1,023.1 to 2,234.8) for a 5.9 percentage-point gain on both Overall and Browser, still leaving 78.2\% of Browser tests unsolved.

Token volume alone also fails to separate models: GPT-6.1~Sol outperforms Claude~Opus~5 using less than two-fifths as many tokens (136.5M vs.\ 352.6M), and exceeds GLM-5.3-Flash and DeepSeek-V4.1-Flash by 5.5--6.7 percentage points at comparable token budgets while sustaining roughly 1.8$\times$ as many turns.
How an agent uses its interaction budget to uncover and verify underlying behavior therefore matters alongside raw compute, which we trace in Section~\ref{sec:analysis}.

\paragraph{Pricing decouples dollar cost from compute.}
Because effective per-token pricing varies by more than an order of magnitude across models, API spend diverges sharply from token usage (Figure~\ref{fig:resource_score}(a)--(b)).
Four models form the cost-performance Pareto frontier (DeepSeek-V4.1-Flash, GLM-5.3-Flash, GPT-6.1~Sol, and Claude~Opus~5.5), whereas Qwen3.8-Max, Kimi~K3, Grok~4.6, and Claude~Opus~5 are strictly dominated by cheaper, higher-scoring alternatives (for example, GLM-5.3-Flash outperforms Grok~4.6 at less than one-fifteenth the cost, and GPT-6.1~Sol outperforms Claude~Opus~5 at less than one-fifth the cost).
The low-cost open-source frontier (DeepSeek-V4.1-Flash and GLM-5.3-Flash, under \$5/task) recovers more than half of the top model's Overall score at under 2\% of its dollar spend, whereas moving from GPT-6.1~Sol to Claude~Opus~5.5 multiplies per-task cost by 8.5$\times$.

\section{Analysis}
\label{sec:analysis}
\subsection{Surface Coverage vs.\ Hidden-Logic Reconstruction}
\label{sec:analysis_exploration_implementation}
\begin{figure}[t]
  \centering
  \includegraphics[width=\linewidth]{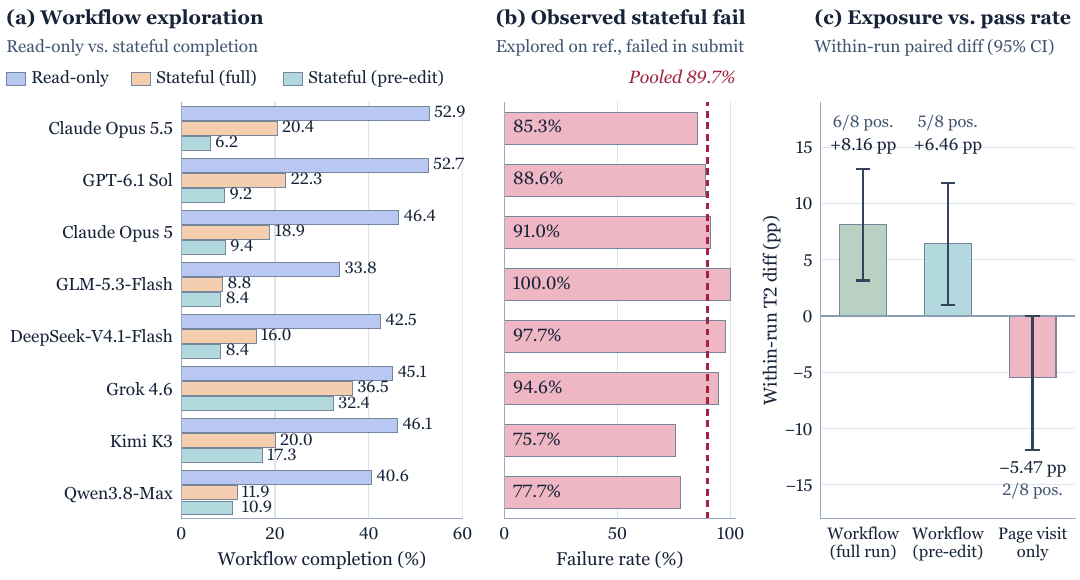}
  \caption{\textbf{Exploration and implementation gaps across all eight models.}
  Models are ordered by Table~\ref{tab:main_results} Overall rank.
  (a) Workflow-pooled completion rates for read-only workflows, stateful workflows over full runs, and stateful workflows completed before the first candidate source-code edit (unweighted site means and full counts in Appendix Table~\ref{tab:cross_model_trajectories}).
  (b) Failure rate in submitted codebases among stateful workflows that agents interacted with on the reference site, computed over manifest-aligned runs (dashed line: 89.7\% pooled failure rate, 6,028/6,723).
  (c) Within-run Browser (T2) pass-rate difference (percentage points, 95\% run-level bootstrap CI) under the strict ordered query-preserving detector comparing explored workflows (full run: +8.16 pp, 6/8 models positive; pre-edit: +6.46 pp, 5/8 positive; driven primarily by read-only workflows, as 73/74 strictly completed stateful workflows still fail) against a target-page visit control (-5.47 pp, 2/8 positive; Appendix Table~\ref{tab:cross_model_linkage}).}
  \label{fig:exploration_gaps}
\end{figure}

To diagnose why agents fail to close the T1-to-T2 gap, we analyze trajectories across all eight models (Figure~\ref{fig:exploration_gaps}; Appendix~\ref{sec:app_cross_model_behavior}, Table~\ref{tab:cross_model_trajectories}). We separate Browser (T2) tests into \emph{read-only workflows} (browsing, viewing, or searching without modifying application state) and \emph{stateful workflows} (multi-step interactions that mutate or persist state, such as submitting forms, updating records, or triggering cross-page changes), and match trajectory logs against them using a permissive route-level detector.

\paragraph{Agents explore surface pages far more thoroughly than hidden state transitions.}
In Figure~\ref{fig:exploration_gaps}(a), every model completes fewer stateful workflows than read-only workflows over full runs (8.8\%--36.5\% stateful vs.\ 33.8\%--52.9\% read-only). Agents also start writing code with limited exposure to underlying state logic: before the first candidate source-code edit, models complete 6.2\%--32.4\% of stateful workflows, with the two highest-scoring models completing 6.2\% (Claude~Opus~5.5) and 9.2\% (GPT-6.1~Sol) pre-edit and performing most of their stateful probing only after editing begins. Pre-edit stateful coverage therefore does not monotonically predict overall score across models: higher-scoring agents rely on interleaved exploration during implementation and stronger code conversion rather than upfront exploration alone. Across manifest-aligned runs, 61.5\% (20,437/33,216) of failed Browser tests never had their workflow completed during exploration. A fine-grained manual audit of 20 independent Grok~4.6 trajectories (13,359 tool calls: 54.8\% exploration, 10.0\% implementation, 27.0\% validation, and 8.2\% other operations; Appendix Figure~\ref{fig:exploration_diagnostics}, Appendix~\ref{sec:app_behavior}) makes this surface-versus-depth gap concrete. Among the 17 trajectories that reached a first implementation edit (the remaining 3 never edited source code), agents had already visited 124 of 127 core page families (97.6\%) and attempted 121 of 122 core workflows (99.2\%), yet reached a terminal outcome in only 4 workflows (3.3\%) before editing. Website-structure correlations on the same 20-site Grok~4.6 subset reinforce this pattern (Appendix~\ref{sec:analysis_website_difficulty}): surface breadth (10 to 32 distinct pages and workflows) shows no consistent association with score among the 8 nonzero-scoring sites (Spearman $\rho = -0.14$), whereas workflow depth (2 to 7.5 steps per typical workflow) is associated with sharply lower scores (mean scores across all 20 sites fall from 5.46\% for the 5 shallowest sites to 2.75\% for the 7 middle sites and 1.00\% for the 8 deepest sites; Spearman $\rho = -0.81$, $p = 0.016$ among nonzero-scoring sites).

\paragraph{Interacting with a workflow rarely yields a working reconstruction of its underlying logic.}
The bottleneck measured by \benchmark{} is not interaction alone: even when agents actively interact with a stateful workflow on the reference site, they rarely reproduce its logic in code. Under the permissive route-level detector (Figure~\ref{fig:exploration_gaps}(b)), 89.7\% (6,028/6,723) of stateful workflows that agents interacted with on the reference site failed in submitted codebases across manifest-aligned runs. High failure rates hold across every model family, ranging from 75.7\% (Kimi~K3) and 85.3\%--88.6\% (Claude~Opus~5.5 and GPT-6.1~Sol) up to 94.6\% for Grok~4.6 (despite its highest stateful exploration rate of 36.5\% in Figure~\ref{fig:exploration_gaps}(a)), 97.7\% for DeepSeek-V4.1-Flash, and 100.0\% for GLM-5.3-Flash. Applying a stricter ordered route-and-action detector that preserves URL query parameters sharpens this distinction between surface viewing and stateful logic (Figure~\ref{fig:exploration_gaps}(c); Table~\ref{tab:cross_model_linkage}). Merely visiting the target page shows no positive association with within-run Browser pass rates ($-5.47$ percentage points, 95\% CI $[-11.90, +0.02]$, positive in 2/8 models). Completing a test's workflow on the reference site is associated with a $+8.16$ percentage-point higher within-run pass rate (95\% CI $[+3.16, +13.03]$, positive in 6/8 models; $+6.46$ percentage points pre-edit, 95\% CI $[+0.99, +11.79]$, positive in 5/8 models), yet this gain comes almost entirely from read-only behaviors: across all manifest-aligned runs, only 74 stateful workflows were strictly completed on the reference site, and 73 of them (98.6\%) still failed in submission (Appendix~\ref{sec:app_cross_model_behavior}).

\paragraph{Requirement-level audit and concrete logic failures.}
Tracing individual requirements across the 20 audited Grok~4.6 trajectories confirms how rarely observed behavior translates into working logic. We treat a requirement as \emph{observed} only when a tool output (such as a screenshot, page content, or interface state) exposes the necessary specification. Across 316 inventoried requirements (covering page groups, stateful workflows, and server behaviors), 111 met the verification criteria (observed in the trajectory, followed by a code edit, and executed under linked hidden tests; Appendix~\ref{sec:app_behavior}). Only 1 (0.9\%) was built accurately; the other 110 (99.1\%) failed, comprising 109 partial or faulty implementations and 1 omission. Concrete case studies in Appendix~\ref{sec:app_reconstruction_analysis} illustrate how surface plausibility masks broken underlying logic: on AMC Theatres, the agent implemented client-side tab switching after opening \nolinkurl{/movies?tab=coming-soon}, yet loading a URL with the \texttt{tab} query parameter failed to activate the requested tab; on Fandango, an isolated local API check of \nolinkurl{/api/checkout/confirm} succeeded (HTTP 201, \$67.87), yet hidden evaluation returned 404 responses for both ticket submission and the seat-selection route; and on Tripadvisor, review submission, readback of the submitted review, and post-restart persistence all failed.

\subsection{Separating Exploration from Logic Reconstruction via Human Traces}
\label{sec:analysis_human_exploration}

\begin{figure}[t]
  \centering
  \includegraphics[width=\linewidth]{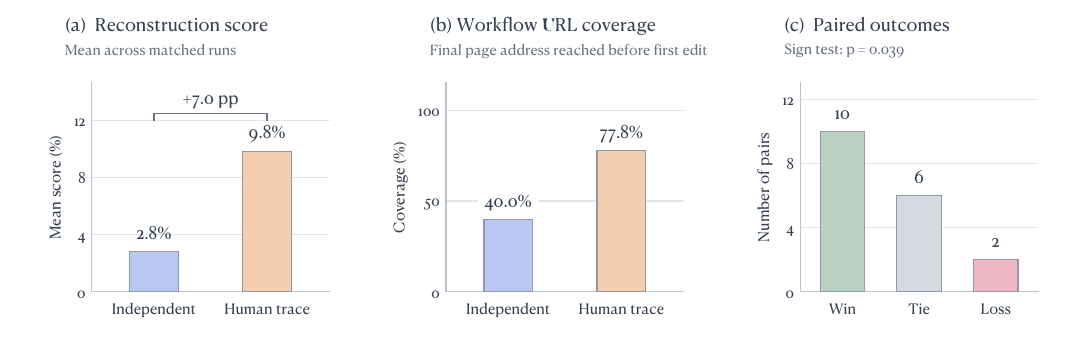}
  \caption{\textbf{Effect of human exploration traces on Grok~4.6.}
  Paired runs across 18 websites (16-hour limit per run) comparing independent exploration with human-trace assistance.
  \textbf{(a)} Unweighted site-mean reconstruction score (2.8\% vs.\ 9.8\%, +7.0 percentage points).
  \textbf{(b)} Site-median share of stateful workflows whose final page URL appears before the first code edit: 40.0\% without a trace (4/10 workflows at the median site) vs.\ 77.8\% with one (7/9).
  \textbf{(c)} Paired score outcomes with trace assistance vs.\ independent exploration: 10 wins, 6 ties, and 2 losses (exact two-sided sign test excluding ties, $p = 0.039$).}
  \label{fig:human_trace_analysis}
\end{figure}

To separate the difficulty of \emph{discovering} hidden workflows from the difficulty of \emph{reconstructing} their underlying logic, we tested whether supplying an expert human exploration trace closes the performance gap. We ran paired comparisons on 18 of the 20 websites from Section~\ref{sec:analysis_exploration_implementation} using Grok~4.6 under the same 16-hour budget. In independent runs, the agent explored the reference site solely through the browser gateway. In trace-assisted runs, it also received a read-only trace recorded by an expert aiming to cover the site thoroughly, logging browser actions, page titles, and extracted text at every page load or state change. Because the trace omits full DOM structures and visual layouts, the agent still had to visit and inspect the reference with its own tools.

Supplying human traces expanded pre-edit workflow exposure. Using an automated URL proxy (whether a stateful workflow's final page URL appears before the first code edit, which is coarser than the 3.3\% audited terminal-outcome rate in Section~\ref{sec:analysis_exploration_implementation}), site-median workflow coverage rose from 40.0\% without a trace to 77.8\% with one (Figure~\ref{fig:human_trace_analysis}(b)). Human exploration also differed sharply in pace and completion: expert sessions lasted a median of just over 5 minutes with more than 450 lightweight browser actions (hovering, scrolling, and clicking) across a median of 28 pages, routinely driving multi-step workflows to completion, whereas independent Grok~4.6 runs took 1.5--2.5 hours across 200--300 turns (tens of seconds per turn), visited roughly 10 distinct URL paths, and often stopped before reaching terminal states.

Yet relieving exploration bottlenecks still left most underlying website logic unreconstructed. Human traces raised the unweighted site-mean reconstruction score across the 18 paired runs from 2.8\% to 9.8\% (+7.0 percentage points; Figure~\ref{fig:human_trace_analysis}(a)), with 10 wins, 6 ties, and 2 losses (exact two-sided sign test excluding ties, $p = 0.039$; Figure~\ref{fig:human_trace_analysis}(c)). Most of this lift came from zero-score failures: nonzero runs increased from 6 of 18 independently to 12 of 18 with trace assistance, and on 7 of the 10 improved sites (including the 5 largest gains: Meetup, Samsung, L.L.Bean, Target, and Backcountry), the independent run failed to produce a launchable site and scored zero. Among the 6 sites where independent exploration already scored above zero, trace assistance improved 3 by passing more browser-workflow tests, tied 1, and regressed on 2 (AMC Theatres fell from 19.8\% to 0\%, and Medium from 7.5\% to 4.5\%). Even when an expert trace demonstrates how to reach multi-step states, inferring and implementing the hidden rules behind those states remains an unsolved bottleneck.

\subsection{Early Stopping Without Stateful Verification}

Across all eight models, runs routinely end well before the 16-hour budget while leaving most stateful Browser tests failing: median run durations span 0.99 to 10.36 hours with 68.1\%--100.0\% of runs ending on the agent's own stop signal (Appendix~\ref{sec:app_cross_model_behavior}, Table~\ref{tab:cross_model_stopping}). Six of the eight models stop below 5 hours at the median (0.99--4.86 hours, 82.4\%--100.0\% self-ended), and only the two Claude models routinely exceed half the budget (medians 8.27 and 10.36 hours, still 68.1\% and 68.6\% self-ended).

To examine how explicit completion checks on end-to-end behavior affect early stopping, we ran a single-task case study on Lowe's using Claude Code's \texttt{/goal} workflow and exit hook with Grok~4.6 under the same 16-hour limit. With \texttt{/goal} enabled, runtime increased from 1.0 to 10.9 hours, tool calls rose from 130 to 879, token usage rose from 10.6M to 87.9M, and the hidden-test score increased from 0\% to 31.2\%. In the trajectory, the \texttt{/goal} workflow prompt drove continuous reconstruction for the first 10.25 hours before the agent made its first exit attempt with 5.75 hours remaining. The hook rejected this exit, prompting an additional 0.65 hours (19 tool calls) of explicit post-restart persistence checks across cart, order, account, and session states. At 10.9 hours, the hook accepted a second exit request after local checks verified exact text across 17 routes, end-to-end HTTP and browser checkout flows, post-restart persistence, and startup health checks. This case study suggests that without explicit verification of hidden state transitions and persistence before exit, agents terminate well before reconstructing the full behavioral specification.

\FloatBarrier
\section{Limitations}
\label{sec:limitations}

\benchmark{} evaluates agents in local, stubbed environments through a single interface that strips JavaScript and CSS, trading production realism for reproducibility. Test coverage is bounded by predefined workflows—verifying reference agreement rather than full equivalence—while binary, checkpoint-based SSIM checks overlook live usability and are sensitive to minor rendering shifts. Finally, outcomes capture behavioral fidelity rather than root causes; trajectory logs surface potential exploration or implementation failures, but offer correlational rather than causal evidence. \space

\section{Conclusion}
\label{sec:conclusion}

Black-box website reconstruction in \benchmark{} highlights a clear gap between active exploration and long-horizon, stateful implementation. Current frontier models still struggle to reconstruct unfamiliar web applications. They leave many workflows unexplored and frequently fail to reproduce observed behavior, even after repeated local testing and revision. Even with human exploration traces, gains come mostly from getting a site to launch rather than recovering its interactive and persistent behavior.

Making progress here will require stronger planning, state tracking, and self-verification over long horizons, as well as broader cross-model and multi-trial evaluations of agent reliability. Following Appendix Table~\ref{tab:benchmark_specification}, we publicly release the benchmark code, Harbor task definitions (with canary GUIDs), local reference environments, bundled oracle solutions, and evaluation verifier and test suites (with reference source code, oracle solutions, and hidden tests withheld from agents during task execution), while keeping agent trajectories and internal verification records private.

{\raggedright
\addtolength{\bibsep}{1.35pt}
\bibliography{iclr2027_conference}
\bibliographystyle{iclr2027_conference}
}

\appendix

\definecolor{AppendixStripe}{HTML}{F8F9FD}
\makeatletter
\newcommand{\appendixtablesetup}{\reftablesetup
  \renewcommand{\tabularxcolumn}[1]{>{\raggedright\arraybackslash}p{##1}}\renewcommand{\refheader}{\rowcolor{white}}\rowcolors{2}{white}{AppendixStripe}\long\def\@makecaption##1##2{\vskip\abovecaptionskip
    {\raggedright\noindent##1: ##2\par}\vskip\belowcaptionskip}}
\makeatother
\newcommand{\appendixwidetablesetup}{\appendixtablesetup\footnotesize\setlength{\tabcolsep}{3pt}}

\clearpage
\raggedbottom
\addtocontents{toc}{\protect\setcounter{tocdepth}{2}}
\begingroup
\renewcommand{\contentsname}{Appendix Contents}
\normalsize\setlength{\baselineskip}{13.5pt}
\setlength{\parskip}{0pt}
\tableofcontents
\endgroup
\clearpage
\section{Website Construction and Test Coverage}
\label{sec:app_inventory}

\subsection{Reference Environments and Scope}

Each reference environment provides a local implementation of selected website functionality, together with the resources and initial state required for exploration. Evaluation compares the candidate implementation against the corresponding reference functionality.

The corpus spans selected website domains and user workflows. Each local reference implements the pages, interactions, and state transitions required for evaluation. External dependencies are replaced with task-specific integrations or omitted when outside the task scope. Email workflows use a local inbox, and payment workflows use a local sandbox that makes no live charge.

We define each distinct behavior under a specified initial condition as one unit of coverage. Route counts characterize the navigation structure, whereas test counts characterize the executable evaluation suite; multiple tests may cover the same behavior. Table~\ref{tab:category_inventory} (Section~\ref{sec:expert_construction}) summarizes the corpus composition by website category. Assessing behavior-level coverage additionally requires a workflow inventory.

\subsection{From Site Inventories to Tests}

Test construction combines manual specification with programmatic expansion. For each website, an expert other than the reference author independently reviews the reference implementation and specifies the tests. Each specification identifies the pages, forms, controls, and workflows to evaluate, concrete inputs, and the observable outcomes expected from each interaction. Construction tools convert these specifications into executable test variants and visual checkpoints. Before inclusion, the reviewing expert checks the tests against the reference environment to verify that their interactions and assertions reflect the intended behavior.

Experts review each assertion used in scoring by asking three questions.
First, where can the agent discover the relevant behavior or public
requirement? Second, do the test actions actually exercise it? Third, does the
assertion distinguish success from a plausible incorrect implementation?

For workflows that create or update a record, observations should verify the user-relevant outcome and the required record contents. Examples include persisted values on a detail page and items displayed in an order summary.

Experts may inspect reference code. Agents, however, must be able to
discover each tested requirement through the permitted interface or public
specification. A hidden storage key, private response header, or internal
JSON field cannot be required unless it is explicitly exposed through information available to the agent. A user-facing JSON export is eligible for testing only when the permitted interface or public specification exposes the required behavior. The review therefore focuses on how
users access the information rather than its file format.

Direct HTTP requests can test page responses and submissions from rendered forms. We report these checks separately from workflows tested through visible controls.

\subsection{Stateful Behavior}

A persistence test separates data storage from subsequent retrieval.
Its initial interaction creates or modifies a record; after a page revisit or
application restart, the test reads that record. Repeating the
write after restart would not establish persistence. The test also specifies
whether the data directory is retained or cleared during the restart.

Multi-user tests specify what another user can access. A second user
is expected to see shared content or to be denied access to private
content, according to the reference's sharing and access rules.
The test identifies authentication setup separately from the user operation
being evaluated. If login or registration is the target behavior, those
steps are part of the test.

Recovery tests specify the rejected operation, the resulting visible feedback, and a
subsequent valid operation. This sequence verifies that rejection leaves the application
in a state from which a user can continue.

\begin{table}[H]
\centering
\appendixtablesetup
\caption{Illustrative test decomposition for a record-saving workflow. Each test targets a distinct user-visible behavior and identifies a corresponding failure mode.}
\label{tab:case_design_example}
\begin{tabularx}{\textwidth}{>{\raggedright\arraybackslash}p{0.17\textwidth}XX}
\toprule
\refheader
\textbf{Behavior} & \textbf{Interaction and observation} & \textbf{Error detected} \\
\midrule
Submission & Fill the rendered form, submit, and inspect the saved record. & A success message appears but the submitted fields are discarded. \\
Reading from another page & Open the record through a list or detail page. & Only the submitting page reflects the change. \\
Persistence & Restart with the same data, reopen the record, and read its contents. & State survives navigation but is lost on process restart. \\
User access & Sign in as another user and try to view the shared or private content. & Ownership or sharing differs from the reference. \\
Recovery & Submit invalid input, inspect the rejection, correct the input, and submit again. & Rejection corrupts state or prevents a subsequent valid operation. \\
\bottomrule
\end{tabularx}
\end{table}

\subsection{Test Classification}
We classify tests by how they run, what they inspect, and which behaviors
they check. Request (T1), Browser (T2), and System (T3) tests cover direct
interface checks, browser-based workflows, and runtime requirements, respectively
(Section~\ref{sec:test_authoring}). Additional annotations identify the
content, control, page response, or application state inspected.

Within T2, L1 tests verify visible content or the immediate outcome of an interaction within a single page or component. L2 tests verify a state change by reading back the resulting state on the same or another page or component. L3 tests add verification involving the application lifecycle, a different user, or recovery from a rejected operation. Levels are assigned by the behavior checked. Tier and level annotations are stored in the task manifest, and manifest validation requires every T2 record to include an L1, L2, or L3 label.

Test variants can share a workflow while checking different requirements, such as rejected input and successful submission. Cases that differ only in identifiers or repeat the same observation share a requirement. Test fixtures encode explicit cases, and the authoring pipeline converts their actions, observations, visual checkpoints, and system checks into executable suites. Manifest validation enforces unique case IDs and unique suite references, though distinct case IDs may describe the same behavior.

The benchmark contains 46,916 tests across 70 websites.
Visual checkpoints are evaluated as part of their associated tests and are
not counted as separate tests.

\subsection{Corpus Scale}
\label{sec:app_corpus_scale}

Table~\ref{tab:corpus_scale} summarizes the scale of the corpus. Across all 70 sites, hidden test suites average 670.2 tests per website (median 561.5), ranging from 302 (Hipcamp) to 2,016 (EveryPlate), with per-site medians of 42.5 Request (T1), 489.5 Browser (T2), and 78.0 System (T3) tests, while complete task bundles range from 4 MB (Blinkist and Ontario Parks) to 2.4 GB (Eat This Much; median 45.5 MB). On the 20-site audited analysis subset (Section~\ref{sec:analysis}), reference sites expose 15--87 distinct URL paths (median 33.0) and 1--15 audited core workflows (median 7.5); across the 19 subset sites with recorded code and API inventories, implementations span 1,456--31,727 lines of code (median 3,169) and 2--117 declared API endpoints (median 65.0).

\begin{table}[H]
\centering
\appendixtablesetup
\setlength{\tabcolsep}{9pt}
\renewcommand{\arraystretch}{1.25}
\caption{Corpus and test-suite scale in \benchmark{}. Test-suite and download metrics cover all 70 tasks in the released corpus; reference implementation metrics cover the 20-site audited subset from Section~\ref{sec:analysis} ($n=19$ for API endpoints and lines of code, excluding Petfinder where those fields are unrecorded).}
\label{tab:corpus_scale}
\vspace{3pt}
\begin{tabularx}{\textwidth}{X r r r r}
\toprule
\refheader
\textbf{Metric (Scope)} & \textbf{Mean} & \textbf{Median} & \textbf{Min} & \textbf{Max} \\
\midrule
\rowcolor{white}
\multicolumn{5}{l}{\textit{Evaluation suite and task bundles (all 70 websites)}} \\
Hidden tests per site & 670.2 & 561.5 & 302 & 2,016 \\
\quad Request (T1) tests & 40.6 & 42.5 & 8 & 79 \\
\quad Browser (T2) tests & 568.1 & 489.5 & 197 & 1,859 \\
\quad Browser tests with visual checkpoints & 139.9 & 109.5 & 17 & 725 \\
\quad System (T3) tests & 61.6 & 78.0 & 10 & 115 \\
Task download size & -- & 45.5\,MB & 4\,MB & 2.4\,GB \\
\midrule
\rowcolor{white}
\multicolumn{5}{l}{\textit{Reference application scale (20-site analysis subset)}} \\
Distinct URL paths ($n=20$) & 35.9 & 33.0 & 15 & 87 \\
Audited core workflows ($n=20$) & 7.7 & 7.5 & 1 & 15 \\
Declared API endpoints ($n=19$) & 61.5 & 65.0 & 2 & 117 \\
Reference source lines of code ($n=19$) & 6,125 & 3,169 & 1,456 & 31,727 \\
\bottomrule
\end{tabularx}
\end{table}

\FloatBarrier

\section{Agent Inputs and Candidate Execution}\label{sec:app_protocol}

\subsection{Observation Interface and Asset Access}

In the main experiments, the agent accesses the reference through a restricted CLI gateway built on the Browser Use automation framework. It can navigate, issue permitted browser actions, and inspect viewport screenshots and Browser Use \texttt{state} snapshots (page metadata and indexed interactive elements). The interface excludes separate debugging clients and general-purpose HTTP access to the reference endpoint.

The gateway permits retrieval of reference media files (images and fonts) and filters out JavaScript and CSS. Agents can reuse media while implementing page layout and interactive behavior from browser observations and public task specifications. HTML-document and JSON/API-response exports, arbitrary page evaluation, and server-side source access are unavailable.

Agents can use local file and development tools to inspect, modify, and debug their own candidates. Public instructions and integration specifications supplement browser observations; for example, they specify the endpoint through which a candidate sends mail. Hidden tests, private reference observations, and scoring outputs are reserved for evaluation. Table~\ref{tab:tool_surface} summarizes this access interface.

\begin{table}[!htbp]
\centering
\appendixtablesetup
\caption{Agent information access in the main experiments.}
\label{tab:tool_surface}
\begin{tabularx}{\textwidth}{>{\raggedright\arraybackslash}p{0.25\textwidth}XX}
\toprule
\refheader
\textbf{Information} & \textbf{Access} & \textbf{Role in reconstruction} \\
\midrule
Rendered reference & Browser screenshots and interface state reported by the gateway & Discover layout, content, controls, and state transitions. \\
Reference media & Gateway retrieval of media files; JavaScript and CSS are filtered out & Reuse media while implementing layout and behavior from observations. \\
Reference internals & No general HTML/API export, arbitrary page evaluation, or server-side source access & Restrict access to implementation details. \\
Public specifications & Task instructions, runtime requirements, and specifications for local services & Specify requirements that browsing alone may not reveal. \\
Candidate implementation & Local file, shell, build, and debugging tools & Implement and check the reconstruction. \\
Hidden evaluation & Unavailable during generation & Assess the submitted website after reconstruction ends. \\
\bottomrule
\end{tabularx}
\end{table}

\subsection{Build and Runtime Requirements}
\label{sec:app_runtime_contract}

The submission is a source tree with an executable \texttt{compile.sh} build script. The verifier copies the tree into a private build directory, removes prebuilt runtime output, and invokes compilation without public network access. Compilation produces a root entry point named \texttt{executable}, which may use other files in the packaged build. The complete build directory is kept unchanged during evaluation.

The process binds to the supplied host and port and writes persistent state
under the assigned data directory. It remains in the foreground and handles
termination signals. The single-process runtime permits threads but forbids
child-process creation after startup. These constraints limit deployment
choices even though the reference and candidate need not share an
implementation language or source organization. Table~\ref{tab:runtime_contract} summarizes these runtime requirements.

\begin{table}[H]
\centering
\appendixtablesetup
\caption{Public candidate runtime requirements. Per-run resource limits are
recorded separately from this runtime contract.}
\label{tab:runtime_contract}
\begin{tabularx}{\textwidth}{>{\raggedright\arraybackslash}p{0.25\textwidth}X}
\toprule
\refheader
\textbf{Component} & \textbf{Requirement} \\
\midrule
Build & No-argument \texttt{compile.sh}; offline build in a relocated directory. \\
Launch & Root \texttt{executable}; packaged dependencies; foreground process. \\
Address & Bind to \texttt{HOST:PORT}. \\
Readiness & HTTP 200 at \texttt{/healthz} with JSON \texttt{\{"status":"ok"\}}. \\
State & Runtime writes beneath \texttt{DATA\_DIR}; use supplied \texttt{SEED} and \texttt{TZ}. \\
Lifecycle & Handle \texttt{SIGTERM}; threads allowed, child processes forbidden. \\
Network & No public network; only the explicitly permitted local services. \\
\bottomrule
\end{tabularx}
\end{table}

\subsection{Mail and Other Local Integrations}

During reference exploration, the agent uses an independent email address assigned to
that trial and reads delivered messages only through the browser inbox.
Candidate runtimes may
send mail through a local write-only endpoint with a public request format,
while only the verifier can read the candidate's mailbox.

Tests use the email verification codes generated during each run to complete the
interaction, then verify the resulting state, such as
successful registration or account access. Payment flows are simulated locally
and require no live charge or external payment credentials.

\subsection{Information Flow}
\label{sec:app_supplementary_views}

Table~\ref{tab:benchmark_specification} lists the inputs and outputs for benchmark preparation, agent execution, evaluation, and release. The authoring row identifies materials prepared for the agent, and the release row describes access after publication. File identifiers and content hashes link each evaluation record to its candidate, tests, and evaluator.

\begin{table}[H]
\centering
\appendixtablesetup
\caption{Information access and saved files at each stage of \benchmark{}.
Private files are stored outside the agent's environment and directories
writable by the candidate.}
\label{tab:benchmark_specification}
\begin{tabularx}{\textwidth}{>{\raggedright\arraybackslash}p{0.15\textwidth}>{\raggedright\arraybackslash}p{0.28\textwidth}>{\raggedright\arraybackslash}p{0.29\textwidth}X}
\toprule
\refheader
\textbf{Stage} & \textbf{Available to agent (or public at release)} & \textbf{Information kept private} & \textbf{Saved output} \\
\midrule
Authoring & instructions, starter code, public runtime requirements & server-side reference source, hidden tests, reference solution & validated website and task-instance records \\
Exploration & restricted reference browser; screenshots, reported interface state, actions, permitted media files & recorded final states and behaviors covered by hidden tests & timestamped agent trajectory \\
Construction & writable candidate files, browser and development tools & reference and evaluator directories & candidate source and submission record \\
Compilation & compilation status only & isolated offline build directory and build logs & read-only \texttt{executable} directory with content hashes \\
Evaluation & no access after submission & hidden tests, reference observations, fixed executors, copying checks & test results, logs, failure evidence, evaluation summary and score \\
Release preparation & publicly released benchmark code, Harbor task definitions (with canary GUIDs), reference websites, oracle solutions, and verifier test suites (withheld from agents at runtime) & agent trajectories, internal verification records, and unpublished files & published task packages and release manifest \\
\bottomrule
\end{tabularx}
\end{table}

\section{Evaluation and Test Validation}
\label{sec:app_evaluator}

\subsection{Reference Observations and Functional Test Results}

To obtain reference observations, the verifier either loads previously captured
observations and screenshots or runs a fixed version of the private reference
during the trial, recording which capture mode was used. These observations are
stored outside the agent's environment. Requirements with explicit expected
values are checked directly.

For a direct test, let $D_i\in\{0,1\}$ denote failure or success. A Browser (T2)
test checks a sequence of browser interactions that completes a user task.
Let $F_i^{\mathrm{PW}}$ and $F_i^{\mathrm{BU}}$ be its results from the fixed
Playwright and Browser Use executors. Functional success is defined as

\begin{equation}
 F_i=\begin{cases}
 D_i, & \text{direct interface or fixed-requirement test},\\
 F_i^{\mathrm{PW}}F_i^{\mathrm{BU}}, & \text{Browser (T2) test}.
 \end{cases}
 \label{eq:functional_verdict}
\end{equation}

Each executor uses an independent candidate runtime and browser state. Browser Use executes test instructions deterministically. Functional test results are determined solely by deterministic checks.

A Browser (T2) test passes its functional checks only when both executors succeed.
Executor disagreements are retained for diagnosis. Tests that
use direct requests and tests that complete a workflow through visible
controls are distinguished when interpreting functional coverage.

\subsection{Visual Replay and Region Selection}

A visual checkpoint specifies its route, action sequence, viewport, regions,
and masks. The verifier creates a fresh candidate runtime for the checkpoint
and replays those actions before taking a screenshot. This run is separate
from functional testing.

Reference and candidate screenshots are converted to RGB and checked against the declared viewport. Regions must lie within the image, be non-overlapping, and contain unmasked pixels. A missing or incorrectly sized candidate screenshot fails the checkpoint. Invalid reference material or an incorrectly specified checkpoint is recorded as an evaluation error.

Masked candidate pixels are replaced by the corresponding reference pixels before SSIM maps are calculated; masked positions are excluded from aggregation. The replacement avoids attributing differences in masked content to nearby unmasked pixels through the local SSIM window. Region and mask definitions are fixed in the test specification before candidate outputs are examined.

\subsection{Baseline-Normalized Similarity}

Large uniform areas can contribute substantial raw similarity while conveying
little about reconstructed foreground content. The comparator uses a
constant-color image as a reference baseline for each region. Its color is
the rounded channel-wise median of the unmasked reference pixels. Candidate
and baseline similarities are computed against the same reference region.

Let $a_{jx}$ and $b_{jx}$ be the candidate and baseline SSIM-map values at
unmasked pixel $x$ in region $j$, after averaging color channels and clipping
to $[0,1]$. Define
\begin{equation}
 g_{jx}=\min\{\max(a_{jx}-b_{jx},0),1-b_{jx}\},
 \qquad h_{jx}=1-b_{jx}.
\end{equation}
The checkpoint similarity before rounding is
\begin{equation}
 \widetilde v=
 \begin{cases}
 \displaystyle\frac{\sum_j\sum_{x\in A_j}g_{jx}}
 {\sum_j\sum_{x\in A_j}h_{jx}},
 & \displaystyle\sum_j\sum_{x\in A_j}h_{jx}>10^{-12},\\[6pt]
 \displaystyle\frac{\sum_j\sum_{x\in A_j}a_{jx}}
 {\sum_j|A_j|}, & \text{otherwise},
 \end{cases}
 \label{eq:visual_similarity}
\end{equation}
where $A_j$ contains the unmasked pixels in region $j$. Aggregation is weighted by the possible improvement over the baseline. The second branch uses raw area-weighted SSIM when the reference has negligible improvement available over its baseline.

SSIM is computed with an odd window size of at most seven pixels, reduced when necessary to fit the evaluated region. Regions smaller than three pixels in either dimension use the comparator's small-region image-moment calculation. Pixel intensities are represented on the 0--255 scale, and the checkpoint similarity $v$ (indexed as $v_{ik}$ for test $i$ and checkpoint $k$) is obtained by rounding $\widetilde v$ to ten decimal places before thresholding. We retain the unrounded area-weighted SSIM and per-region scores for diagnostic analysis.

\subsection{Binary Credit and Diagnostic Values}

\begin{equation}
 p_i=F_i\prod_{k\in\mathcal V_i}\mathbf 1[v_{ik}\geq\tau],
 \qquad S_{c,s,r}=\frac{100}{N_s}\sum_{i=1}^{N_s}p_i,
 \qquad P_{c,s,r}=q_{c,s,r}S_{c,s,r}.
 \label{eq:app_test_score}
\end{equation}
Here $N_s$ is the number of tests for site $s$, $c$ identifies the agent
configuration, and $r$ identifies the trial. The set $\mathcal V_i$ contains
the visual checkpoints of test $i$; its empty product is one. The indicator
$q\in\{0,1\}$ is zero for submissions disqualified for unauthorized copying
and one otherwise. The shared evaluator uses $\tau=0.99$.

Equation~\ref{eq:app_test_score} gives equal weight to each test across all tiers and levels. A test receives one point when its functional checks succeed and every visual checkpoint meets $\tau$, and zero otherwise. Continuous checkpoint values are retained for error analysis. Table~\ref{tab:scoring_metrics} and Figure~\ref{fig:paired_t2_execution} summarize the score components and execution flow.

\begin{table}[H]
\centering
\appendixtablesetup
\caption{Score components and diagnostic measures. Every test has equal weight.}
\label{tab:scoring_metrics}
\begin{tabularx}{\textwidth}{>{\raggedright\arraybackslash}p{0.24\textwidth}XX}
\toprule
\refheader
\textbf{Quantity} & \textbf{Definition} & \textbf{Interpretation} \\
\midrule
Functional result $F_i$ & Equation~\ref{eq:functional_verdict} & Direct-test success or success by both Browser (T2) executors. \\
Checkpoint similarity $v_{ik}$ & Equation~\ref{eq:visual_similarity}, rounded to ten decimals & Continuous similarity; must meet the threshold for credit. \\
Test point $p_i$ & $F_i\prod_k\mathbf 1[v_{ik}\geq\tau]$ & One or zero, including T1 and T3. \\
Trial score $S$ & $100\sum_i p_i/N_s$ & Percentage of declared tests passed. \\
Trial score after disqualification $P$ & $qS$ & Zero for a submission disqualified for copying. \\
Configuration score $M_c$ & Equation~\ref{eq:test_pooled} & Percentage of tests passed across eligible trials. \\
Tier/level pass rates & Mean test points within each category & Results by test category; categories receive no additional weight. \\
\bottomrule
\end{tabularx}
\end{table}

Ties in the primary trial score are resolved by first considering the T1 pass rate and then the T3 pass rate. Tests from both tiers contribute to the primary score in the standard manner. Disqualification decisions and their outcomes are recorded separately from suspected-copy flags, and $q$ is determined according to the final disqualification decision.

Trial scores use the site's fixed test count $N_s$ as the denominator. Candidate failures and absent submissions receive zero credit (Appendix~\ref{sec:app_experimental_details}), whereas missing or malformed test outputs invalidate the trial rather than shrinking $N_s$.

\begin{figure}[H]
\centering
\fbox{\begin{minipage}{\dimexpr\linewidth-2\fboxsep-2\fboxrule\relax}
Direct-test result, or success by both Browser (T2) executors,
$\longrightarrow F_i$.
Playwright replay of specified visual checkpoints $\longrightarrow v_{ik}$.
\[
 p_i=F_i\prod_{k\in\mathcal V_i}\mathbf 1[v_{ik}\geq\tau],\qquad
 S_{c,s,r}=\frac{100}{N_s}\sum_{i=1}^{N_s} p_i,\qquad
 P_{c,s,r}=q_{c,s,r}S_{c,s,r}.
\]
The visual product is one when no checkpoint is specified. A separate
copying check determines $q_{c,s,r}$. Tier-specific pass rates are
reported alongside the pooled aggregate $M_c$ (Equation~\ref{eq:test_pooled}).
\end{minipage}}
\caption{Execution and scoring pipeline. Visual values
are normalized against a constant-color baseline and must meet the recorded threshold
for test credit ($\tau=0.99$ in the shared evaluator).
Each test contributes one binary point.}
\label{fig:paired_t2_execution}
\end{figure}

\subsection{Validation of the Test Suite}
\label{sec:app_validation}

\paragraph{Reviewing assertions and running the reference.}

Assertion review verifies that the tests specify intended behaviors that agents can discover from the reference implementation or public specification. Reference execution verifies that the implemented tests complete successfully and produce the expected results under the specified conditions.

Each task is validated against its reference oracle: a known reference implementation used to verify test execution. Inclusion requires reviewed assertions and two independent complete validation runs of the final reference and test versions, each achieving a raw reward of exactly one. Across all 70 reviewed website tasks, both independent oracle runs on each reference website produced a passing result for every test ID and achieved a raw reward of 1.0.

\paragraph{Sensitivity to incorrect reconstructions.}

Negative controls assess whether the test suite can reject targeted reconstruction errors. Injected defects include nonfunctional controls, disabled submissions, dropped form inputs, state loss after restart, and incorrect user ownership.

Each modified implementation is evaluated against its unmodified counterpart using identical tests and execution conditions. We distinguish tests that detect the injected defect from failures caused by unrelated issues, such as startup errors. On Confluence and Simplify-Jobs (a 70-test validation subset per website), four alternative correct implementations altered internal storage, client-side rendering, CSS class names, or API paths while preserving user-visible behavior. All four passed every test on the modified components (27/27, 12/12, 27/27, and 21/21) and all 70 tests per set with zero extra failures. On the same two websites, ten defective variants injecting targeted functional, persistence, isolation, or visual faults failed all 107 targeted tests while all control tests continued to pass. In addition, during test authoring across 1,795 checks on 42 websites, altering the checked result or removing the step that produces it caused every check to fail.

\paragraph{Rendering and executor stability.}

We assess the visual threshold by comparing repeated reference renders with controlled visual perturbations, including missing foreground content, layout shifts, and typography changes. The resulting similarity distributions indicate whether incidental rendering variation overlaps with meaningful reconstruction errors. Threshold comparisons use identical saved outputs, or the same candidate and test set. In the two visual-defect variants on Confluence (a hidden page section and altered fonts), visual similarity scores ranged from 0.13 to 0.68, well below the $\tau=0.99$ threshold.

Executor agreement is summarized by four paired Playwright and Browser Use outcomes: both pass, Playwright only, Browser Use only, and neither passes. Disagreements are analyzed using the executed actions, reference observations, and resulting candidate outputs. In a cross-machine re-evaluation of 18 submissions across GLM-5.3-Flash, Kimi~K3, and Qwen3.8-Max, 7,508 of 7,510 test results (99.97\%) were identical (with the two differences caused by a reference timeout on the first machine), visual similarity scores differed by less than 0.0001 between machines, Playwright and Browser Use agreed on all 1,447 Browser (T2) tests executed on both machines, and median hidden evaluation time was 67 minutes on the first machine and 81 minutes on the second. Table~\ref{tab:calibration_algorithm} summarizes these empirical validation results.

\begin{table}[H]
\centering
\appendixtablesetup
\caption{Empirical validation of the hidden test suite across oracle repeatability, defect sensitivity, visual discrimination, and cross-machine stability.}
\label{tab:calibration_algorithm}
\begin{tabularx}{\textwidth}{>{\raggedright\arraybackslash}p{0.23\textwidth}>{\raggedright\arraybackslash}p{0.27\textwidth}X}
\toprule
\refheader
\textbf{Validation check} & \textbf{Scope} & \textbf{Measured outcome} \\
\midrule
Oracle repeatability & 70 reference sites (46,916 tests) & 100\% pass rate in 2 independent full runs per site (raw reward 1.0). \\
Implementation invariance & 2 sites (Confluence, Simplify-Jobs; 70 tests each) & 4 alternative valid implementations passed all modified-component tests (27/27, 12/12, 27/27, 21/21) and 70/70 overall with 0 regressions. \\
Defect sensitivity (targeted) & 2 sites (10 defective variants) & 107/107 targeted tests failed; all control tests continued to pass. \\
Defect sensitivity (authoring) & 42 sites (1,795 checks) & 1,795/1,795 checks failed when the checked result or producing step was altered. \\
Visual discrimination & Confluence (2 visual-defect variants) & Baseline-normalized SSIM ranged from 0.13 to 0.68 vs.\ threshold $\tau = 0.99$. \\
Cross-machine repeatability & 18 submissions (7,510 test results) & 7,508/7,510 identical verdicts (99.97\%; 2 differences from a reference timeout); SSIM differed by $<0.0001$. \\
Dual-executor agreement & 18 submissions (1,447 T2 tests) & Playwright and Browser Use agreed on 1,447/1,447 executed T2 tests. \\
\bottomrule
\end{tabularx}
\end{table}

\FloatBarrier

\section{Experimental Configuration and Aggregation}
\label{sec:app_experimental_details}

\subsection{Shared Task Interface and Agent Settings}

The main experiments use the same reference-access configuration across
agents. The browser gateway provides interactive observations and access to
reference media files while filtering out JavaScript and CSS. For each agent,
we record the model and reasoning setting, command-line client and harness
versions, instructions, and resource limits applied to the run.

All reported runs use a 16-hour generation limit. Compilation and
verification run in a separate environment with their own time, CPU,
and memory limits. Across all timed evaluation trials, hidden verification took a median of 66 minutes (range 54--96 minutes). Table~\ref{tab:model_configuration} lists the shared agent and harness settings, and Table~\ref{tab:evaluation_configuration} summarizes
the applied evaluation protocol.

\begin{table}[H]
\centering
\appendixtablesetup
\caption{Agent run configuration.}
\label{tab:model_configuration}
\begin{tabularx}{\textwidth}{
  >{\raggedright\arraybackslash}p{0.13\textwidth}
  >{\raggedright\arraybackslash}p{0.29\textwidth}
  >{\raggedright\arraybackslash}X
}
\toprule
\refheader
\textbf{Group} & \textbf{Required field} & \textbf{Value} \\
\midrule
Agent & harness name & Harbor 0.25.0; Claude Code 2.1.268 (7 models); Codex CLI v0.160.0--v0.162.1 (GPT-6.1 Sol) \\
Reasoning & reasoning effort/\allowbreak{}budget & \texttt{max} \\
Sampling & temperature, top-$p$ & Default temperature and top-$p$ \\
Limits & maximum output tokens & No maximum output-token limit \\
Transport & retry policy, timeout, concurrency & 1 trial per job; 1 concurrent agent. Harbor: at
most 2 retries, with waits of 1--60~s. \\
Generation & wall clock & 16~h \\
Build & timeout & 20~min \\
Verifier & wall clock / CPU / memory / storage & 8~h / 8~vCPUs / 8~GiB / 20~GiB \\
\bottomrule
\end{tabularx}
\end{table}

\begin{table}[H]
\centering
\appendixtablesetup
\caption{Pinned evaluation protocol settings across all trials. Site-specific
parameters (viewports, initial states, and reference revisions) are read from
each task manifest and recorded with the trial receipt.}
\label{tab:evaluation_configuration}
\begin{tabularx}{\textwidth}{>{\raggedright\arraybackslash}p{0.24\textwidth}X}
\toprule
\refheader
\textbf{Component} & \textbf{Applied setting} \\
\midrule
Executors & Playwright 1.61.0 and Browser Use 0.12.6 CDP (deterministic), each using an independent candidate runtime and browser state for T2 workflows; separate Playwright replay for visual checkpoints. \\
Rendering \& browser & Chromium; WebsiteBench Linux fonts v1; motion disabled; locale \texttt{en-US}; timezone \texttt{UTC}; light color scheme. \\
Visual scoring & RGB screenshots at declared viewports; masked pixels replaced by reference before SSIM (odd window $\le 7$~px, 0--255 scale), rounded to 10 decimals; threshold $\tau = 0.99$. \\
Isolation \& state & Relocated offline build and verifier environment; loopback-only candidate network; fresh runtime, browser context, profile, and \texttt{DATA\_DIR} per formal case; local mail and payment sandboxes only. \\
Scheduling \& seeds & 8 logical shards, at most 4 workers; 20~min build timeout; 8~h verifier wall clock, 8~vCPUs, 8~GiB memory, 20~GiB storage; case seed derived from trial seed and case ID. \\
Test scoring & Equal-weight binary credit ($p_i \in \{0,1\}$) across 46,916 tests ($N_s \in [302, 2{,}016]$); copying disqualification $q_{c,s,r} \in \{0,1\}$; ties broken by T1 then T3 pass rate. \\
Failure handling & Build/runtime failures and \texttt{CANDIDATE\_ABSENT} receive zero credit and stay eligible; infrastructure failures are excluded (test-level retries reuse the original seed). \\
\bottomrule
\end{tabularx}
\end{table}

\subsection{Failure and Missing-Result Accounting}

For attempted submissions, compilation failures and runtime-interface failures
produce an all-zero result set. An untouched scaffold is recorded as
\texttt{CANDIDATE\_ABSENT} and does not produce a reward file. Under the
failure-accounting rule, copying-disqualified trials ($q_{c,s,r}=0$),
compilation or runtime-interface failures, and absent submissions remain
eligible trials in $\mathcal{R}_{c,s}$ with $P_{c,s,r}=0$: they contribute zero
to the numerator while keeping all $N_s$ tests for site $s$ in the denominator
of Equation~\ref{eq:test_pooled}. The analysis records zeros assigned to absent
submissions separately from results obtained through executed tests. By
contrast, trials invalidated by infrastructure failures are excluded from
$\mathcal{R}_{c,s}$ and omitted from both the numerator and the denominator.

Test-level infrastructure retries reuse the original seed within the same trial, while job-level retries restart the trial separately. When a retry occurs, the logs keep both the failed run and the retry reason. In the main evaluation, infrastructure-invalidated trials were retried when possible, but 1--3 sites remained without an eligible trial for certain models (see per-model eligible counts $n$ in Table~\ref{tab:cross_model_stopping}); those sites are excluded from both the numerator and denominator of Equation~\ref{eq:test_pooled} and from paired site-level comparisons.

\subsection{Score Aggregation and Statistical Comparisons}

We calculate the paper's aggregate score using
Equation~\ref{eq:test_pooled}.
For configuration $c$, let $\mathcal R_{c,s}$ be the set of eligible
trials on site $s$ ($|\mathcal R_{c,s}| \in \{0,1\}$ in the main
evaluation), let $\mathcal S$ be the 70-site set, and let
$\mathcal S_c = \{s \in \mathcal S : |\mathcal R_{c,s}| > 0\}$ denote
the sites with at least one eligible trial. The aggregate gives equal
weight to each test result across eligible trials:

\begin{equation}
 \overline P_{c,s}=\frac{1}{|\mathcal R_{c,s}|}
 \sum_{r\in\mathcal R_{c,s}}P_{c,s,r}\quad(s\in\mathcal S_c),
 \qquad M_c=\frac{\sum_{s\in\mathcal S_c}N_s|\mathcal R_{c,s}|\overline P_{c,s}}
 {\sum_{s\in\mathcal S_c}N_s|\mathcal R_{c,s}|}.
\end{equation}

Here $N_s$ is the scored test count for site $s$, and valid zero scores remain in both $\overline P_{c,s}$ and $M_c$. Sites without an eligible trial ($s \notin \mathcal S_c$) have no defined site mean and are excluded from both $M_c$ and paired comparisons.

Each eligible test receives equal weight in $M_c$, so websites with
more tests have greater influence on the aggregate. EveryPlate has
2{,}016 tests and Hipcamp has 302. To test whether model rankings
depend on test-count weighting (Section~\ref{sec:results}), we also
perform equal-weight site-level paired comparisons between
configurations $c$ and $d$ over their common eligible site set
$\mathcal S_c \cap \mathcal S_d$: we compute per-site score
differences $\overline P_{c,s} - \overline P_{d,s}$ so every shared
website counts once, report the mean difference and win rate, and
estimate 95\% confidence intervals via 10{,}000 site-cluster
bootstrap resamples over shared sites.

\subsection{Evaluation Records}

Each result records the agent run, reference environment, submitted candidate,
test results, evaluator revision, analysis inputs, visual threshold, and
browser runtime. Additional inputs, such as human traces, are recorded only when used.

The run summary averages outputs containing numeric rewards and records missing or malformed outputs separately. Reevaluation of saved candidates and rescoring of stored test results are recorded as derived evaluations under the original run identity.

\FloatBarrier

\section{Agent Behavior and Trajectory Analysis}
\label{sec:app_behavior}

This appendix expands the diagnostic analyses in Section~\ref{sec:analysis} across two complementary levels of granularity.
First, Appendix~\ref{sec:app_cross_model_behavior} presents automated trajectory analyses across all eight evaluated models, covering workflow exploration coverage, observed stateful failure rates, strict exploration-to-pass-rate linkage, and cross-model stopping behavior over archived full-corpus trajectories and manifest-aligned runs.
Next, Appendices~\ref{sec:app_grok_audit_rules}--\ref{sec:analysis_website_difficulty} report a fine-grained manual audit of 20 independent Grok~4.6 trajectories (standard runs without human-trace assistance or continuation hooks, with 17 trajectories reaching a first source edit, 18 containing complete tool-call logs for revision-cycle counts, and 8 achieving nonzero scores; note that the 18 complete-log subset differs from the 18-website paired human-trace subset in Section~\ref{sec:analysis_human_exploration}).
Finally, Appendix~\ref{sec:app_behavior_taxonomy} defines the qualitative behavioral taxonomy used as an interpretive framework for the concrete failure traces in Appendix~\ref{sec:app_reconstruction_analysis}.

\subsection{Cross-Model Trajectory and Stopping Analysis}
\label{sec:app_cross_model_behavior}

We analyze trajectories and archived execution records across all eight models to evaluate workflow exploration coverage, the gap between observed workflows and working implementations, the association between exploration and hidden-test pass rates, and run-termination behavior across model families.

\paragraph{Workflow exploration and implementation gap across models.}
We distinguish \emph{read-only workflows} (browsing, viewing, or searching without modifying application state) from \emph{stateful workflows} (multi-step interactions that mutate or persist application state, such as form submissions, record updates, and cross-page state changes). To measure coverage of both workflow types over full runs and prior to each run's first candidate source-code edit, we parse both Claude Code tool logs (\texttt{Bash}, \texttt{Write}, \texttt{Edit}) and Codex CLI logs (\texttt{exec}), separating reference-site interactions (\texttt{reference:8080}) from candidate-site checks (\texttt{localhost}). We first apply a permissive route-level detector (matching base URL paths without query parameters) to establish an upper bound on workflow coverage.

Table~\ref{tab:cross_model_trajectories} reports per-model exploration coverage alongside submission failure rates on observed stateful workflows. Every model completes fewer stateful workflows than read-only workflows: across the eight models, stateful coverage spans 8.8\%--36.5\% (unweighted site means 13.5\%--39.0\%), compared with 33.8\%--52.9\% (site means 35.9\%--58.0\%) for read-only workflows. Before the first source-code edit, agents complete 6.2\%--32.4\% of stateful workflows. Across manifest-aligned runs, 61.5\% (20,437/33,216) of failed Browser tests never had their workflow completed during exploration, and 89.7\% (6,028/6,723) of explored stateful workflows still failed in the submitted codebase. Submission failure rates on observed stateful workflows remain high across all eight models, ranging from 75.7\% (Kimi~K3) and 77.7\% (Qwen3.8-Max) to 97.7\% (DeepSeek-V4.1-Flash) and 100.0\% (GLM-5.3-Flash), with even the two highest-scoring models failing 85.3\% (Claude~Opus~5.5) and 88.6\% (GPT-6.1~Sol). Site-level traces illustrate the same pattern: on BoardGameGeek, Claude~Opus~5.5 interacted with 342/512 stateful workflows over 16.0 hours yet failed 340/342 (99.4\%); on Warby Parker, Grok~4.6 interacted with 413/791 stateful workflows (371/413 failed, 89.8\%) and GLM-5.3-Flash interacted with 346/791 (346/346 failed, 100.0\%).

\begin{table}[H]
\centering
\appendixtablesetup
\rowcolors{3}{AppendixStripe}{white}
\setlength{\tabcolsep}{4pt}
\renewcommand{\arraystretch}{1.25}
\caption{Cross-model workflow exploration coverage (permissive route-level detector) and observed stateful failure across all eight models. Read-only, stateful, and pre-edit stateful columns report workflow-pooled percentages with unweighted site means in parentheses. Observed stateful failure reports submission failure rates (failed/total counts in parentheses) over runs whose archived per-case verdicts align with the frozen test manifest.}
\label{tab:cross_model_trajectories}
\vspace{3pt}
\newcommand{\failurecell}[2]{\makebox[2.25em][r]{#1}~\makebox[5.5em][l]{(#2)}}
\begin{tabularx}{\textwidth}{X *{3}{>{\centering\arraybackslash}p{0.145\textwidth}} c}
\hiderowcolors
\toprule
\multirow{2}{*}[-2.5pt]{\textbf{Model}} &
\multicolumn{3}{c}{\textbf{Workflow exploration coverage (\%)}} &
\multirow{2}{*}[-2.5pt]{\makecell[c]{\textbf{Observed stateful}\\\textbf{failure (\%)}}} \\
\cmidrule(lr){2-4}
 & \textbf{Read-only} & \textbf{Stateful} & \textbf{Pre-edit st.} & \\
\midrule
\showrowcolors
Claude Opus 5.5 & 52.9 (58.0) & 20.4 (27.0) & \hphantom{0}6.2 \hphantom{0}(9.2) & \failurecell{85.3}{1,420/1,664} \\
GPT-6.1 Sol & 52.7 (55.6) & 22.3 (28.6) & \hphantom{0}9.2 (13.4) & \failurecell{88.6}{941/1,062} \\
Claude Opus 5 & 46.4 (49.5) & 18.9 (22.8) & \hphantom{0}9.4 (11.9) & \failurecell{91.0}{728/800} \\
GLM-5.3-Flash & 33.8 (35.9) & \hphantom{0}8.8 (13.5) & \hphantom{0}8.4 (12.9) & \failurecell{100.0}{478/478} \\
DeepSeek-V4.1-Flash & 42.5 (45.8) & 16.0 (23.3) & \hphantom{0}8.4 (11.4) & \failurecell{97.7}{756/774} \\
Grok 4.6 & 45.1 (48.3) & 36.5 (39.0) & 32.4 (35.6) & \failurecell{94.6}{1,143/1,208} \\
Kimi K3 & 46.1 (49.0) & 20.0 (26.0) & 17.3 (22.6) & \failurecell{75.7}{405/535} \\
Qwen3.8-Max & 40.6 (42.9) & 11.9 (16.0) & 10.9 (15.3) & \failurecell{77.7}{157/202} \\
\bottomrule
\end{tabularx}
\end{table}

\paragraph{Exploration-to-pass-rate linkage.}
Because the route-level detector strips URL query parameters (which can conflate base paths such as \texttt{/} across harder stateful workflows and simpler parameterized read-only pages), we also evaluate a stricter ordered route-and-action detector over the manifest-aligned runs that retains URL query strings and requires observed page reads within the same browser session (Table~\ref{tab:cross_model_linkage}). Under this strict detector, completing a Browser test's workflow on the reference site is associated with a $+8.16$ percentage-point higher within-run pass rate (95\% run-bootstrap CI $[+3.16, +13.03]$, positive in 6/8 models), and completing it before the first code edit adds $+6.46$ percentage points (95\% CI $[+0.99, +11.79]$, positive in 5/8 models). By contrast, merely visiting the target page shows no positive association ($-5.47$ percentage points, 95\% CI $[-11.90, +0.02]$, positive in 2/8 models). Under this stricter criterion, 94.9\% (31,530/33,216) of failed Browser tests lacked a detected workflow completion, and only 74 stateful workflows were strictly completed across all manifest-aligned runs, of which 73 (98.6\%) still failed in submission. Thus, the overall pass-rate gain associated with strict exploration is driven almost entirely by read-only behaviors, whereas stateful workflows remain largely unsolved even when observed in full.

\begin{table}[H]
\centering
\appendixwidetablesetup
\renewcommand{\arraystretch}{1.25}
\setlength{\tabcolsep}{3pt}
\caption{Association between reference-site workflow exposure and hidden Browser test pass rates across manifest-aligned runs (strict ordered query-preserving detector). \emph{Pooled exposed} and \emph{Pooled other} report test-pooled pass rates, whereas \emph{Within-run diff} gives the unweighted mean of paired exposed-minus-unexposed differences (in percentage points, pp) across \emph{eligible runs} containing both test types (and thus need not match the pooled difference). Confidence intervals (95\%) use 10,000 run-level bootstrap resamples; \emph{Pos./est.\ models} counts estimable models with a positive within-run difference.}
\label{tab:cross_model_linkage}
\vspace{3pt}
\begin{tabularx}{\textwidth}{X c c c c c c}
\toprule
\refheader
\textbf{Reference exposure} &
\makecell[c]{\textbf{Pooled}\\\textbf{exposed (\%)}} &
\makecell[c]{\textbf{Pooled}\\\textbf{other (\%)}} &
\makecell[c]{\textbf{Within-run}\\\textbf{diff (pp)}} &
\makecell[c]{\textbf{95\% CI}\\\textbf{(pp)}} &
\makecell[c]{\textbf{Eligible}\\\textbf{runs}} &
\makecell[c]{\textbf{Pos./est.}\\\textbf{models}} \\
\midrule
\makecell[l]{Workflow completed\\(full run)} & 20.73 & 13.83 & $+8.16$ & $[+3.16, +13.03]$ & 44 & 6/8 \\
\makecell[l]{Workflow completed\\before 1st edit} & 15.83 & 14.14 & $+6.46$ & $[+0.99, +11.79]$ & 42 & 5/8 \\
\midrule
Target page visited (control) & 11.48 & 15.03 & $-5.47$ & $[-11.90, +0.02]$ & 58 & 2/8 \\
\bottomrule
\end{tabularx}
\end{table}

\paragraph{Stopping behavior across models.}
Shallow exploration and incomplete implementation occur well before most models exhaust the 16-hour budget. Table~\ref{tab:cross_model_stopping} summarizes per-model eligible site counts ($n$), median run duration, and self-ended rate (runs terminating on the agent's own stop signal within the 16-hour budget) alongside Table~\ref{tab:main_results} Overall scores. Across all eight models, median run duration spans 0.99 to 10.36 hours and self-ended rates range from 68.1\% to 100.0\%. Only the two Claude models routinely run past half of the 16-hour budget (median 10.36 hours for Claude~Opus~5.5 and 8.27 hours for Claude~Opus~5, with 68.6\% and 68.1\% self-ended). The remaining six models stop much earlier: GPT-6.1~Sol finishes at a median of 4.86 hours (82.4\% self-ended), while the other five models stop after medians of 0.99 to 3.44 hours with 91.0\%--100.0\% of runs ending on the agent's own stop signal.

\begin{table}[H]
\centering
\appendixtablesetup
\setlength{\tabcolsep}{5.5pt}
\renewcommand{\arraystretch}{1.25}
\caption{Per-model eligible site counts ($n$), runtime, and stopping behavior across all eight models alongside Table~\ref{tab:main_results} Overall scores. Eligible sites ($n$) denote websites with an eligible main-evaluation trial out of 70 after excluding infrastructure-invalidated runs; self-ended denotes runs terminating on the agent's own stop signal within the 16-hour budget.}
\label{tab:cross_model_stopping}
\vspace{3pt}
\begin{tabularx}{\textwidth}{X c c c c}
\toprule
\refheader
\textbf{Model} & \textbf{Eligible sites ($n$)} & \textbf{Overall (\%)} & \textbf{Median run time (h)} & \textbf{Self-ended (\%)} \\
\midrule
Claude Opus 5.5 & 70 & 26.1 & 10.36 & \hphantom{0}68.6 \\
GPT-6.1 Sol & 68 & 20.2 & \hphantom{0}4.86 & \hphantom{0}82.4 \\
Claude Opus 5 & 69 & 17.1 & \hphantom{0}8.27 & \hphantom{0}68.1 \\
GLM-5.3-Flash & 70 & 14.7 & \hphantom{0}0.99 & \hphantom{0}97.1 \\
DeepSeek-V4.1-Flash & 67 & 13.5 & \hphantom{0}2.74 & \hphantom{0}91.0 \\
Grok 4.6 & 70 & 12.1 & \hphantom{0}3.44 & 100.0 \\
Kimi K3 & 68 & 10.6 & \hphantom{0}3.08 & \hphantom{0}91.2 \\
Qwen3.8-Max & 69 & \hphantom{0}7.3 & \hphantom{0}1.85 & \hphantom{0}91.3 \\
\bottomrule
\end{tabularx}
\end{table}

\FloatBarrier

\subsection{Fine-Grained Grok~4.6 Audit: Data and Coding Rules}
\label{sec:app_grok_audit_rules}

To examine how the cross-model gaps above unfold at the level of individual tool calls, requirements, and local revision rounds, we conduct a separate diagnostic subset study consisting of 20 dedicated Grok~4.6 reconstruction trajectories. Because these dedicated diagnostic runs are separate from the main leaderboard evaluation and include 12 zero-score build or launch failures, their unweighted 20-site mean (2.73\%; test-pooled 2.08\%) differs from Grok~4.6's main-evaluation score in Table~\ref{tab:main_results} (12.1\%). Reconstruction scores follow Equation~\ref{eq:app_test_score}.

\newpage
\paragraph{Tool-call coding rules.}
We use each recorded tool call as the counting unit and assign it to one of four mutually exclusive activity groups: exploration, implementation, validation, and other operations. Classification uses the requested operations, their targets, and available tool outputs.

\begin{itemize}
\item \textbf{Exploration.}
Calls that inspect or interact with the reference website to obtain information about its appearance, content, or behavior. Examples include navigation, screenshots, interface-state inspection, and interactions that probe workflows.
\item \textbf{Implementation.}
Calls that explicitly create or modify the candidate's source code, styles, assets, or application configuration, including revisions after local testing. Calls that only produce build outputs, screenshots, or test logs without modifying source files are classified by their requested operation rather than as implementation.
\item \textbf{Validation.}
Calls that check the candidate through builds, runtime checks, browser interactions, HTTP requests, or inspection of test results and diagnostic logs. Comparisons between candidate observations and the reference also count as validation. These checks use information available to the agent during reconstruction.
\item \textbf{Other operations.}
Supporting calls include environment preparation, directory listing, and general local-file inspection. Reading candidate source files without editing them belongs to this group; inspecting test results or diagnostic logs belongs to validation.
\end{itemize}

\paragraph{Calls containing multiple activities.}
A call containing multiple commands or browser actions counts once. When several activity definitions apply, we use the fixed priority order: implementation, validation, exploration, then other operations. A call that edits source code and runs a local check is assigned to implementation. A call that inspects the reference and candidate without editing is assigned to validation.

\paragraph{Counting, aggregation, and log completeness.}
Failed calls and retries are classified by their requested operations, and each recorded retry counts separately. Calls with missing results are classified when the request identifies the operation and target; calls with insufficient evidence for classification are reported separately. Timestamped events identify reference exploration, implementation, candidate testing, and revision, which may interleave within a run. Activity shares pool classified calls across all 20 trajectories, whereas reference-interaction counts and completed revision cycles are summarized per run. Of the 20 audited Grok~4.6 trajectories, 18 contain complete tool-call logs; Petfinder and Target lack the result of the final implementation tool call, so their observed revision counts are retained as lower bounds in the trajectory records and those two runs are excluded only from the edit--test--revise cycle distribution.

\subsection{Exploration Coverage, Requirement Implementation, and Revision Cycles}
\label{sec:app_grok_audit_findings}

We apply the coding rules in Appendix~\ref{sec:app_grok_audit_rules} to quantify how Grok~4.6 allocates tool calls, what it covers before writing code, how accurately it implements observed requirements, and how extensively it iterates locally (Section~\ref{sec:analysis_exploration_implementation}).

\paragraph{Tool allocation and pre-edit exploration coverage.}
Across the 20 audited trajectories, Grok~4.6 issued 13{,}359 tool calls: 54.8\% for exploration, 10.0\% for implementation, 27.0\% for validation, and 8.2\% for other operations. Exploration coverage is measured prior to each run's first source edit across the 17 trajectories that reached an implementation edit. Before editing code, agents visited 124 of 127 core page families and attempted 121 of 122 core workflows, yet reached terminal outcomes for only 4 of the 122 workflows.

\begin{figure}[H]
  \centering
  \includegraphics[width=\linewidth,keepaspectratio]{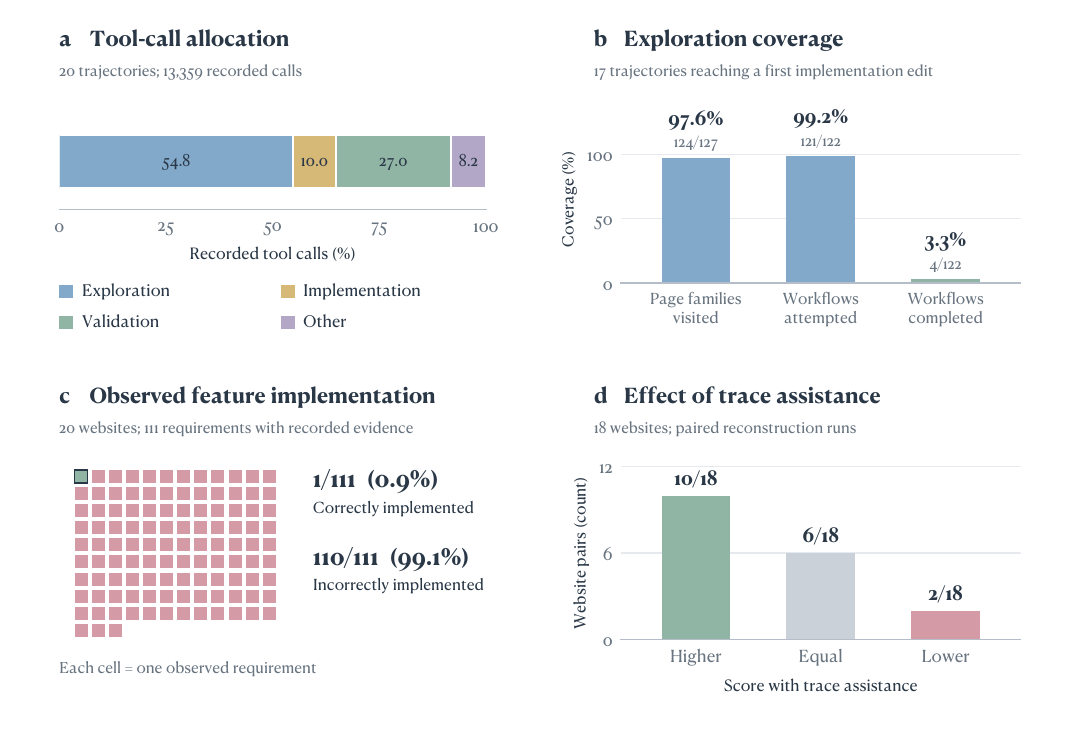}
  \caption{Consolidated exploration and reconstruction diagnostics for the Grok~4.6 analysis subsets in Section~\ref{sec:analysis}. (a) Activity shares across 13,359 tool calls from 20 trajectories. (b) Coverage before the first implementation edit in each of the 17 eligible trajectories: 124 of 127 core page families visited, 121 of 122 core workflows attempted, and 4 of 122 workflows reaching a terminal outcome. (c) Implementation of 111 observed requirements with sufficient evidence for assessment across 20 websites: one was implemented correctly and 110 were mismatched (109 partial or incorrect and 1 omitted). (d) In paired runs across the 18 websites, trace-assisted runs scored higher than independent runs on 10, the same on 6, and lower on 2.}
  \label{fig:exploration_diagnostics}
\end{figure}

\newpage
\paragraph{Implementation of observed requirements.}
Across the 20 websites, we inventoried 316 requirements covering page groups, stateful workflows, and server behaviors (such as sign-up with email verification, catalog filtering and sorting, and post-restart persistence). A requirement was included among the 111 assessed observed requirements only when three conditions held: the trajectory showed that the agent observed it, the run made a code edit, and the linked hidden tests executed on the submitted website. The remaining 205 requirements missed at least one condition, for example because the submitted server failed to start so its tests could not run, or because the run never edited code. A requirement counted as correctly implemented only when all of its linked hidden tests passed. Of the 111 assessed requirements, 1 was implemented correctly and 110 were mismatched (109 partial or faulty implementations and 1 omission). Figure~\ref{fig:exploration_diagnostics} consolidates these diagnostics alongside the 18-website paired human-trace comparison (10 higher, 6 tied, 2 lower).

\begin{figure}[H]
  \centering
  \includegraphics[width=\linewidth,keepaspectratio]{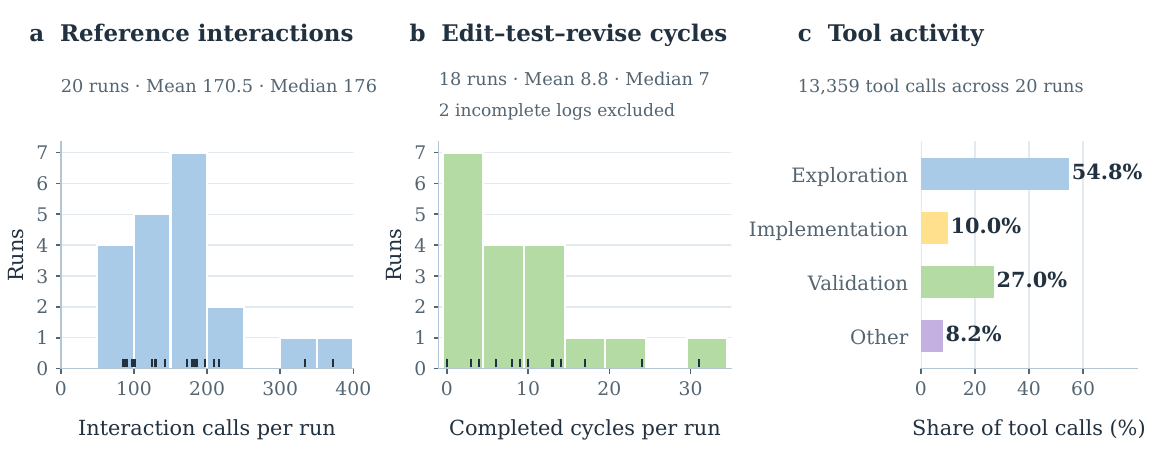}
  \caption{Recorded trajectory diagnostics.
(a) Reference-interaction tool calls per run ($N=20$); each batched
call counts once. (b) Observed edit--test--revise cycles per run
($N=18$), excluding two logs with missing final tool results.
Short marks indicate
individual observations in (a) and (b). (c) Activity shares pooled
across 13{,}359 tool calls from the same 20 runs. Local checks use
information available during reconstruction.}
  \label{fig:trajectory_diagnostics}
\end{figure}

\paragraph{Reference interactions and local revision cycles.}
This requirement-level failure rate persists despite substantial reference interaction and repeated local debugging. Figure~\ref{fig:trajectory_diagnostics} details per-run reference interaction volume and local revision loops across the same 20 Grok~4.6 trajectories. Reference-interaction counts include tool calls requesting navigation, clicking, typing, or other browser interactions on the reference; each batched call counts once (including failed requests), while observation-only calls are excluded. A completed edit--test--revise cycle consists of a successful candidate source edit, a completed local browser, HTTP, or runtime check, and a subsequent successful source edit in strictly increasing agent turns (compilation is optional, and repeated checks without another edit count once). Across all 20 runs, agents averaged 170.5 reference-interaction calls per run (median 176); across the 18 complete logs (excluding Petfinder and Target, as noted in Appendix~\ref{sec:app_grok_audit_rules}), agents completed a mean of 8.8 edit--test--revise cycles per run (median 7).

\FloatBarrier

\subsection{Website Structure and Reconstruction Scores}
\label{sec:analysis_website_difficulty}

Having examined agent-side exploration, implementation, and revision patterns, we test which structural properties of the reference websites predict low reconstruction scores across the same 20 audited Grok~4.6 runs. Scores reflect end-to-end performance under the fixed Grok~4.6 configuration, including exploration, implementation, and runtime delivery. Compilation and runtime-contract failures receive zero credit and can prevent functional evaluation.
We group all 20 websites by workflow depth.

\paragraph{Functional domain tags.}
For this 20-site analysis, we group websites using two non-exclusive functional tags rather than the nine mutually exclusive categories in Table~\ref{tab:category_inventory}: the shopping and service tags apply to eight and ten sites, respectively, with two included in both groups (covering 16 distinct websites; the remaining four belong to neither group). Reconstruction scores were low across both groups. Among websites with nonzero scores, the two shopping websites averaged 6.70\% (SD 0.98 percentage points) and the seven service websites averaged 6.73\% (SD 6.20 percentage points, with overlapping tags allowing a site in both groups to enter both means). The gap between means (under 0.05 percentage points) is much smaller than the within-group standard deviations, and given the small nonzero sample sizes (especially $n=2$ for shopping), these results show no clear relationship between functional group and reconstruction difficulty.

\paragraph{Workflow depth versus breadth.}
We characterize each reference site by workflow depth (the number of steps in a typical workflow, ranging from 2 to 7.5 steps) and breadth (the combined count of audited core page families and core workflows, ranging from 10 to 32), counted from the audit inventories used in Section~\ref{sec:analysis_exploration_implementation} rather than the raw URL-path counts (15--87) in Table~\ref{tab:corpus_scale}. The two measures are only weakly related. Neither page count nor breadth shows a consistent association with score among nonzero-scoring sites (breadth Spearman $\rho{=}{-}0.14$). By contrast, deeper workflows are associated with sharply lower scores: across all 20 sites, mean scores fall from 5.46\% for the five shallowest sites to 2.75\% for the seven middle sites and 1.00\% for the eight deepest sites, and among sites with nonzero scores, depth and score are strongly negatively rank-correlated (Spearman $\rho{=}{-}0.81$, $p{=}0.016$). This task-side pattern matches the agent-side trajectory evidence in Appendices~\ref{sec:app_cross_model_behavior} and~\ref{sec:app_grok_audit_findings}: agents rarely complete multi-step workflows, and scores drop lowest on sites whose core workflows require the most steps.

\subsection{Qualitative Framework for Interpreting Agent Behavior}
\label{sec:app_behavior_taxonomy}

Whereas Appendices~\ref{sec:app_cross_model_behavior}--\ref{sec:analysis_website_difficulty} quantify tool calls, workflow coverage, revision cycles, and site structure, Table~\ref{tab:cognitive_hierarchy} defines a conceptual taxonomy of nine qualitative behavioral categories informed by theories of human cognition. These categories serve as an interpretive framework for tracing failure mechanisms in concrete runs (Appendix~\ref{sec:app_reconstruction_analysis}) rather than as quantitatively tabulated counts in the main experiments.

\begin{table}[H]
\centering
\appendixtablesetup
\renewcommand{\arraystretch}{1.15}
\caption{Categories for interpreting agent behavior during website reconstruction.}
\label{tab:cognitive_hierarchy}
\begin{tabularx}{\textwidth}{@{}>{\centering\arraybackslash}p{0.06\textwidth}>{\raggedright\arraybackslash}p{0.29\textwidth}X@{}}
\toprule
\refheader
\textbf{No.} & \textbf{Activity} & \textbf{Agent Behavior} \\
\midrule
0 & Understanding the Task & Identify the reconstruction objective, constraints, and success criteria. \\
1 & Inspecting the Interface & Identify UI elements, layout, content, and visible state from observations. \\
2 & Exploring the Reference & Choose interactions to discover states, behaviors, and workflows not yet observed. \\
3 & Mapping Website Structure & Describe the pages, components, navigation paths, and relationships among them. \\
4 & Understanding Workflows & Infer how user actions trigger state transitions and enable workflows. \\
5 & Predicting Action Effects & Infer how actions affect application state and predict their effects on related components. \\
6 & Planning & Divide the reconstruction task into implementation and testing steps. \\
7 & Implementation & Implement the observed structure and behavior in frontend and backend code. \\
8 & Testing and Revision & Inspect local test results and revise the implementation or plan. \\
\bottomrule
\end{tabularx}
\end{table}

Understanding the task relates to goal representation and problem formulation \citep{newell1972human}. Inspecting the interface and exploring the reference draw on visual representation \citep{marr2010vision} and active perception \citep{aloimonos1988active}, respectively. Mapping website structure relates to program comprehension \citep{von1995program}. Understanding workflows relates to mental model theory \citep{johnson1983mental}, and predicting action effects relates to causal reasoning \citep{pearl2003causality}. Planning draws on human problem-solving theories \citep{wallace1960plans}, implementation on reflective design \citep{schon1986reflective}, and testing and revision on metacognition and cognitive monitoring \citep{flavell1979metacognition}.

We assign qualitative labels from recorded actions and agent-produced files. Reference screenshots, interface states, navigation, and interactions provide evidence of interface inspection and exploration. Notes about pages and components, followed by code changes, provide evidence of website mapping and implementation. Explicit plans, local tests, error inspection, and revisions provide evidence of planning, testing, and revision. Labels for workflow understanding or prediction of action effects require a recorded prediction or an implementation of the relevant state transition or dependency. Each record identifies whether the agent inspected the reference or its candidate. Unlike the four mutually exclusive tool-call activity groups in Appendix~\ref{sec:app_grok_audit_rules}, these qualitative labels may overlap.

\begingroup
\raggedbottom
\FloatBarrier

\section{Reconstruction Analysis}
\label{sec:app_reconstruction_analysis}
\label{sec:app_case_study}

This section traces concrete Grok~4.6 reconstruction failures from reference observations to saved implementations and hidden-test outcomes, illustrating how the aggregate gaps in Section~\ref{sec:analysis} (Figures~\ref{fig:exploration_gaps} and~\ref{fig:human_trace_analysis}) and Appendix~\ref{sec:app_behavior} manifest in individual runs.

\subsection{Exploration and Implementation Case Studies}
\label{app:analysis3_case_studies}
The three case studies below examine independent Grok~4.6 runs, each illustrating a distinct breakdown in the observe--implement--verify loop: an isolated local API check that masks missing routes under hidden evaluation (Fandango), client-side state logic that omits an observed URL query parameter (AMC Theatres), and a visual asset mismatch that remains unrepaired even after local screenshot inspection (PetSmart). Identifiers \texttt{sN:cK} use zero-based indices for the agent turn (\texttt{sN}) and tool call (\texttt{cK}).

\medskip
\begin{samepage}
\noindent\fcolorbox{blue!55!black}{RefStripe}{\begin{minipage}{\dimexpr\linewidth-2\fboxsep-2\fboxrule\relax}
\textbf{Fandango: a successful local booking check}\hfill Grok~4.6\par
\smallskip
\textit{Reference behavior.} Book three seats, E2--E4, for \textit{Mutiny} at
Regal Union Square, totaling \$67.87, and reach confirmation and ticket history.
\end{minipage}}

\paragraph{Observed actions and local test.}
\begin{description}
\raggedright
\item[\texttt{s49:c1}, \texttt{s50:c0}, \texttt{s51:c0}: observe confirmation.]
The agent reviewed the reference booking, clicked confirmation, and
inspected the resulting state. The reference confirmed seats E2--E4 for \$67.87.
\item[\texttt{s224:c0}, \texttt{s228:c0}: implement the catalog and server.]
The agent wrote the candidate catalog and server, including the
\nolinkurl{/api/checkout/confirm} endpoint.
\item[\texttt{s233:c0}, \texttt{s235:c0}: exercise the local API.]
The local API check reached confirmation with HTTP 201 and a total of 6,787 cents (\$67.87). The booking was stored, the selection was cleared, and the stored booking was checked.
\end{description}

\paragraph{Final state.}
In the saved implementation, the confirmation button is connected to \nolinkurl{/api/checkout/confirm}. When invoked, the server persists the booking and clears the selection state, after which the client redirects on a successful response.

\paragraph{Interpretation.}
The local API check reproduced the observed booking outcome; however, as noted in Appendix~\ref{sec:app_additional_failures}, hidden evaluation returned 404 responses for both ticket submission and the seat-selection route.
\end{samepage}

\medskip
\noindent\fcolorbox{blue!55!black}{RefStripe}{\begin{minipage}{\dimexpr\linewidth-2\fboxsep-2\fboxrule\relax}
\textbf{AMC Theatres: the URL query does not select the tab}\hfill Grok~4.6\par
\smallskip
\textit{Reference behavior.} The reference exposes a Coming Soon navigation
state and movie list.
\end{minipage}}

\paragraph{Observed actions and query handling.}
\begin{description}
\raggedright
\item[\texttt{s64:c0}: observe the Movies page.]
The agent inspected the Coming Soon navigation, filters, and a 23-movie listing.
\item[\texttt{s100:c0}, \texttt{s101:c0}: probe the Coming Soon URL.]
The agent opened \nolinkurl{/movies?tab=coming-soon} and captured the resulting page.
\item[\texttt{s218:c0}, \texttt{s221:c0}: implement the catalog and server.]
The agent added the movie catalog and the request handler for the Movies page.
\item[\texttt{s233:c2}: implement tab switching.]
The agent modified the frontend to read \texttt{data-movies-tab} and apply the selected tab.
\end{description}

\paragraph{Final state.}
The candidate's \texttt{page\_movies} implementation does not parse the
\texttt{tab} query parameter. Code inspection also found no parser or
alias for the \texttt{movie-list} state. The evaluation records report failed
interface checks.

\paragraph{Interpretation.}
The catalog and client-side tab switching functionality were implemented; however, loading a URL with a \texttt{tab} query parameter failed to activate the requested state.

\medskip
\begin{samepage}
\noindent\fcolorbox{blue!55!black}{RefStripe}{\begin{minipage}{\dimexpr\linewidth-2\fboxsep-2\fboxrule\relax}
\textbf{PetSmart: correct labels with incorrect images}\hfill Grok~4.6\par
\smallskip
\textit{Reference behavior.} Fish, Bird, and Small Pet category cards show
the corresponding animals.
\end{minipage}}

\paragraph{Observed categories and image selection.}
\begin{description}
\raggedright
\item[\texttt{s8:c0}: observe the reference homepage.]
The screenshot pairs the category labels with the corresponding
animal artwork before implementation.
\item[\texttt{s280:c1}: write the catalog.]
The agent assigned specific asset files to the category keys.
\item[\texttt{s283:c0}: write the renderer.]
The agent constructed category cards whose labels select images through \texttt{img(key)}.
\item[\texttt{s324:c0}: inspect the candidate homepage.]
The last captured homepage shows dog artwork under Fish, Bird, and Small Pet.
\item[\texttt{s325:c0}--\texttt{c2}, \texttt{s326:c0}: finish local work.]
The agent inspected the source and rebuilt the files needed to run the website. No subsequent repair of the category-image mapping is recorded.
\end{description}

\paragraph{Final state.}
The homepage connects each label to its category key, but the keys select
unrelated assets: two dog ``Deals'' images and a Dalmatian grooming image.
The lookup helper prefixes each selected filename with
\nolinkurl{/static/source/}. The incorrect category-to-file assignments
account for the images seen in the candidate screenshot.

\paragraph{Interpretation.}
Although the agent observed the correct category-to-image mapping on the reference homepage and later inspected a screenshot of its own homepage showing the wrong artwork, it never repaired the asset assignments. The available test logs do not map this mismatch to a specific failing test.
\end{samepage}

\subsection{Additional Failure Examples}
\label{sec:app_additional_failures}

Beyond the three single-workflow traces above, inspecting trajectories and failed hidden tests across the audited corpus reveals four recurring failure modes: \emph{runtime delivery failures}, where candidates fail to compile or satisfy the runtime contract and prevent functional evaluation; \emph{workflow failures}, which interrupt multi-step sequences of user actions; \emph{content mismatches}, affecting page appearance, text, product details, or element locators; and \emph{interface mismatches}, involving incorrect status codes, response fields, or state updates.

Three site-level examples illustrate how these modes compound in end-to-end tests:
\begin{itemize}
\item \textbf{Fandango (interface and route mismatch).} Despite passing its local \nolinkurl{/api/checkout/confirm} check (Appendix~\ref{app:analysis3_case_studies}), hidden evaluation returned 404 responses for both ticket submission and the seat-selection route.
\item \textbf{Medium (content and workflow failure).} The candidate lacked a locatable email input, sent no verification email, and consequently failed downstream session checks.
\item \textbf{Tripadvisor (workflow and persistence failure).} The candidate failed across review submission, readback of the submitted review, and persistence of the review after restart.
\end{itemize}
Across these sites, failures stemmed from missing routes or controls and broken state propagation between earlier inputs and later verification steps, even when isolated endpoints or pages worked locally.

\endgroup

\section{Extended Related Work}
\label{sec:app_related_work}

Table~\ref{tab:benchmark_comparison} expands the positioning discussion in
Section~\ref{sec:related}. The comparison separates the evidence supplied to
the system, the agent objective, the submitted artifact, and the evaluation
signal.

\paragraph{Agent inputs and tasks.}
Web-agent benchmarks supply an objective to complete within an existing
system. WebArena~\citep{zhou2024webarena} asks agents to execute operations
within self-hosted e-commerce, forum, content-management, and code-hosting
sites. Mind2Web~\citep{deng2023mind2web} evaluates next-action prediction
using recorded interactions. SaaS-Bench~\citep{shi2026saas} evaluates
professional workflows across 23~SaaS systems. These tasks specify the desired
outcome, while agents must determine how to reach it.

Website-generation benchmarks supply observations from which to reconstruct
an interface. Design2Code~\citep{si2025design2code} provides a screenshot;
Interaction2Code~\citep{Xiao_2025} provides interactive prototypes;
IWR-Bench~\citep{chen2026iwrbench} provides interaction videos and crawled
static assets; and UI2App~\citep{chen2026ui2appbenchmarkingvisualinteraction}
provides screenshots of multiple application states. ProgramBench~\citep{programbench}
instead supplies a reference executable and documentation that agents can
use to investigate program behavior.

In the main \benchmark{} task, agents choose which pages and interactions to
inspect on a running reference website. Public instructions specify the
reconstruction objective, runtime requirements, and local integrations;
browser observations supply evidence about the website's appearance and
behavior. Exploration and implementation share a fixed time budget, and
agents may revisit the reference during development. The submitted website
therefore depends on both the observations collected and how they are
implemented.

\paragraph{Agent outputs and evaluation criteria.}
WebArena~\citep{zhou2024webarena}, VisualWebArena~\citep{koh2024visualwebarena},
and SaaS-Bench~\citep{shi2026saas} evaluate actions or their outcomes in
existing systems. Design2Code~\citep{si2025design2code} and
WebCode2M~\citep{webcode2m} evaluate generated webpages primarily through
visual similarity, and Design Arena~\citep{designarena2026video} ranks
video-to-website outputs by human preference. Vision2Web~\citep{vision2web} includes multi-page
frontend and full-stack websites with functional checks.
UI2App~\citep{chen2026ui2appbenchmarkingvisualinteraction} evaluates
executable web applications, including their interactions and state
management. IWR-Bench~\citep{chen2026iwrbench} evaluates interactive behavior
reconstructed from a recorded video. Table~\ref{tab:benchmark_comparison} focuses on representative web-agent and website-generation benchmarks; other related benchmarks discussed in the main text or this appendix (e.g., WebCode2M, Design Arena, Interaction2Code, VISTA, Sketch2Code, and ProgramBench) are omitted for brevity.

\benchmark{} requires a website that can be started independently, respond
to HTTP requests, and persist data. Functional checks verify user operations;
lifecycle checks examine state after reloads or restarts; and multi-user
checks examine sharing and access permissions. Visual checks compare
screenshots at declared routes, states, viewports, and regions. A test passes
when its functional checks succeed and every declared visual checkpoint meets
the shared threshold $\tau=0.99$. Candidates may use
different implementations within the runtime requirements in
Appendix~\ref{sec:app_runtime_contract}.

\paragraph{Exploration and implementation.}
The main comparison holds the reference-access policy and generation budget
fixed across agents. Agents can still collect different observations and
allocate different amounts of time to exploration, implementation, and local
testing. Their final scores measure the combined outcome of these activities.
The human-trace experiment examines how additional inputs
affect reconstruction under its stated conditions.

ProgramBench~\citep{programbench} also asks agents to investigate and reproduce
reference behavior. Its executable and documentation provide a different
observation interface from the restricted browser and media access in
\benchmark{}. In both settings, reconstruction requires collecting evidence
about the reference and implementing the observed behavior.

\paragraph{Related reconstruction tasks and score interpretation.}
Traditional reverse engineering recovers components, relationships, and
design information from an existing implementation~\citep{chikofsky1990reverse}.
The main \benchmark{} task supplies browser access to the reference while
withholding its source code and executable. The task shares the use of
observations with model learning, where queries and responses constrain a
state machine~\citep{angluin1987learning, vaandrager2017model}, and program
synthesis from examples, where input--output pairs constrain an executable
program~\citep{gulwani2011automating}. Here, agents choose browser
interactions and produce a runnable website.

Different implementations can produce the same tested behavior. For example,
a record can survive a restart whether it is stored in a database or a file.
Test credit depends on the observed outcome under the specified initial
state, input sequence, and lifecycle conditions.

\begingroup
    \begin{table}[H]
    \centering
    \appendixwidetablesetup
    \caption[Comparison of \benchmark{} with related benchmarks]{
    Comparison with representative web-agent and website-generation benchmarks.
    Among the compared settings, \benchmark{} requires agents to actively explore an existing website,
    recover its implicit browser-observable specification, and reconstruct it as
    a runnable offline site. Scale uses each benchmark's reported units.}
    \label{tab:benchmark_comparison}

    \vspace{3pt}
    \setlength{\tabcolsep}{1.9pt}
    \renewcommand{\arraystretch}{1.25}
    \renewcommand{\tabularxcolumn}[1]{>{\raggedright\arraybackslash\hspace{0pt}}p{#1}}
    \begin{tabularx}{\textwidth}{
      >{\raggedright\arraybackslash}p{68pt}
      >{\raggedright\arraybackslash}p{49pt}
      >{\raggedright\arraybackslash}p{49pt}
      >{\raggedright\arraybackslash}p{50pt}
      >{\raggedright\arraybackslash}p{45pt}
      >{\raggedright\arraybackslash}p{36pt}
      >{\centering\arraybackslash}p{25pt}
      >{\centering\arraybackslash}X}
    \toprule
    \refheader

    \multirow{2}{*}[-2.5pt]{\textbf{Benchmark}}
    &
    \multicolumn{3}{c}{\textbf{Task Setup}}
    &
    \multicolumn{2}{c}{\textbf{Agent Task}}
    &
    \multicolumn{2}{c}{\textbf{Evaluation}}
    \\

    \cmidrule(lr){2-4}
    \cmidrule(lr){5-6}
    \cmidrule(lr){7-8}
    \refheader

    &
    \textbf{Source}
    &
    \textbf{Scale}
    &
    \textbf{Specification}
    &
    \textbf{Objective}
    &
    \textbf{Result}
    &
    \makecell[c]{\textbf{Visual}\\\textbf{eval}}
    &
    \textbf{Functional}
    \\

    \midrule

    Mind2Web\newline\citep{deng2023mind2web}
    &
    Static traces
    &
    2,350 tasks;\newline 137 sites
    &
    Task instruction
    &
    Operate
    &
    Actions
    &
    \xmark
    &
    Action match
    \\

    WebArena\newline\citep{zhou2024webarena}
    &
    Self-hosted sites
    &
    812 tasks;\newline 5 sites
    &
    Task instruction
    &
    Operate
    &
    Actions
    &
    \xmark
    &
    State check
    \\

    VisualWebArena\newline\citep{koh2024visualwebarena}
    &
    Self-hosted sites
    &
    910 tasks;\newline 3 sites
    &
    Task instruction
    &
    Operate
    &
    Actions
    &
    \xmark
    &
    State check
    \\

    SaaS-Bench\newline\citep{shi2026saas}
    &
    Deployable SaaS
    &
    106 tasks;\newline 23 systems
    &
    Task instruction
    &
    Operate
    &
    Actions
    &
    \xmark
    &
    Checkpoints
    \\

    \midrule

    Design2Code\newline\citep{si2025design2code}
    &
    Screenshot
    &
    484 pages
    &
    Provided artifact
    &
    Generate
    &
    Webpage
    &
    \cmark
    &
    \xmark
    \\

    Vision2Web\newline\citep{vision2web}
    &
    Prototype + requirements
    &
    193 tasks;\newline 16 categories
    &
    Provided artifact
    &
    Generate
    &
    Website
    &
    \cmark
    &
    \cmark
    \\

    UI2App\newline\citep{chen2026ui2appbenchmarkingvisualinteraction}
    &
    State screenshots
    &
    95 state sets;\newline 600 screenshots
    &
    Provided artifact
    &
    Generate
    &
    Runnable app
    &
    \cmark
    &
    \cmark
    \\

    IWR-Bench\newline\citep{chen2026iwrbench}
    &
    Video + assets
    &
    113 tasks;\newline 100 sites
    &
    Provided artifact
    &
    Reconstruct
    &
    Webpage
    &
    \cmark
    &
    \cmark
    \\

    \midrule

    \rowcolor{AppendixStripe}
    \ourmethod{\benchmark{}} \textit{(Ours)}
    &
    Self-hosted sites
    &
    70 sites;\newline 46,916 tests
    &
    Browser exploration
    &
    Explore + Reconstruct
    &
    Runnable website
    &
    \cmark
    &
    \cmark
    \\

    \bottomrule
    \end{tabularx}

    \end{table}
\endgroup

\FloatBarrier

\section{Interpretation and Reproducibility}
\label{sec:app_reproducibility}

The benchmark measures agreement with tested reference behaviors under a fixed observation interface and resource budget. In the main setting, agents may reuse reference media, while JavaScript and CSS remain inaccessible. Performance therefore reflects the ability to reconstruct appearance and behavior from interactive observations, permitted media, and public task specifications.

To support reproduction, the public release provides the benchmark code, Harbor task definitions (with canary GUIDs), reference websites, oracle solutions, and the evaluation verifier and test suites (while reference source code, oracle solutions, and test assertions remain withheld from agents during execution); agent trajectories and internal verification records remain private. Evaluation records link each run to its task instructions, tool interface, reference environment, submitted candidate, test suite, evaluator revision, configuration, and evaluation status; analysis manifests list included trials, exclusions, and whether each score comes from original evaluation, candidate re-evaluation, or offline rescoring so reported statistics can be recomputed directly.

\end{document}